\documentclass[journal]{IEEEtran}

\usepackage{amsmath}
\usepackage{amssymb}
\usepackage{booktabs}
\usepackage{cite}
\usepackage{graphicx}
\usepackage{float}
\usepackage{placeins}
\usepackage[dvipsnames]{xcolor}
\usepackage{url}
\usepackage[hidelinks]{hyperref}
\usepackage{tabularx}
\usepackage{array}

\graphicspath{{figures/}}
\usepackage{bm}

\newcommand{\revised}[1]{{#1}}

\begin{document}
	
	\title{Friction Compensation for Improved Sensorless Force Estimation in dVRK-Si}
	
	\author{Hao Yang$^{1}$ and Jie Ying Wu$^{1}$%
		\thanks{$^{1}$Department of Computer Science, Vanderbilt University, Nashville, TN, USA.}
        }
	
	\maketitle
	\begin{abstract}
		Accurate tool--tissue force information can enable safer manipulation, haptic feedback, and quantitative tissue assessment in robot-assisted minimally invasive surgery, but adding distal force sensors to surgical instruments remains challenging.
		Sensorless force estimation instead infers interaction force from robot motion and measured joint effort.
		Recent work showed that learning-based sensorless force estimation methods that were effective on first-generation da Vinci Research Kit (dVRK) systems degrade substantially on the dVRK-Si.
		This paper presents a torque-space friction compensation and residual-filtering pipeline for improving sensorless force estimation on the dVRK-Si.
		Our method identifies joint friction from quasi-static excitation data, trains a friction-separated free-space torque model, applies friction compensation with velocity-dependent scaling, and then filters the remaining residual with a motion-dependent smoothed deadband and exponential moving average.
		On low-speed contact datasets, friction compensation reduces force-magnitude RMSE from 5.81\,N to 1.30\,N.
		On a fast/slow hybrid teleoperation dataset, our method reduces RMSE from 2.36\,N to 1.22\,N and reduces the spurious force estimates during free-space motion from 67\% to 11\%.
		In silicone-phantom palpation, our method reduces mean contact force-magnitude RMSE from 6.65\,N to 1.46\,N and provides tissue stiffness estimates that are more consistent with the force/torque sensor reference.
		These results suggest that friction compensation, combined with causal residual filtering, can improve dVRK-Si force estimation and enable tissue characterization.
		
	\end{abstract}
	
	\begin{IEEEkeywords}
		Surgical robotics, sensorless force estimation, friction identification, friction compensation, dVRK-Si, teleoperation, causal residual filtering.
	\end{IEEEkeywords}
	
	\section{Introduction}

	Control of tool-tissue interaction forces is central to safe and effective surgical manipulation \cite{Okamura2009HapticFeedback,Bergholz2023HapticMeta}.
	In many teleoperated surgical systems, particularly da Vinci$^\text{\textregistered{}}$ Surgical System prior to the da Vinci 5 (Intuitive Surgical Inc., CA) platforms, direct haptic feedback is limited or unavailable. As a result, surgeons must often infer interaction forces indirectly from visual cues such as tissue deformation and instrument motion \cite{Trute2024VisualCues,lanfranco2004robotic}. Although direct force sensing at the tool tip can provide accurate force measurements, routine integration of such sensors into surgical instruments remains challenging due to constraints on miniaturization, sterilization, biocompatibility, cost, fluid resistance, and long-term robustness \cite{Trejos2010ForceSensingSurvey,Shahzada2016Sensorization}.
	
	Sensorless force estimation provides an alternative to direct force sensing by inferring interaction forces from robot measurements. This has been investigated on the da Vinci Research Kit (dVRK), an open-source research platform derived from retired da Vinci Surgical Systems~\cite{Kazanzides2014DVRK}, and more recently on the second generation dVRK-Si platform~\cite{Xu2025DVRKSi}. In these studies, researchers estimate the joint torques required to execute free-space robot motion and subtract them from the measured joint torques. They assume that the resulting torque residuals arise from robot-tissue interaction and transform these residuals to Cartesian forces through the robot's spatial Jacobian~\cite{Fontanelli2017DVRKModeling,Wang2019DVRKDynamicID,Yilmaz2020NNForce,Wu2021LearnedCorrection,Yang2025TMRB}.
    
    This approach, however, is only accurate when external tool-tissue interaction forces account for most of the residual torque. When friction, inaccurate gravity compensation, motion-dependent dynamics, or controller artifacts produce torques comparable in magnitude to the true contact torque, the residual torque no longer provides a reliable basis for predicting Cartesian interaction forces \cite{Yang2025TMRB}.
    This limitation is particularly pronounced on the dVRK-Si system, where the patient-side manipulator introduces larger proximal gravity loads, additional braking and harmonic-drive transmission effects that increase joint friction, and more complex internal dynamics than the dVRK \cite{Yang2025TMRB}. Sensorless force-estimation methods that perform well on dVRK also show substantially higher errors on the dVRK-Si: the same learning-based estimator's average force RMSE rises from 0.96~N (3.07\% of the force range) on the dVRK Classic to 2.16~N (5.21\% of the force range) on the dVRK-Si, roughly a 2$\times$ increase~\cite{Yang2025TMRB}.
	
\begin{figure*}[htbp]
    \centering
    \includegraphics[
        width=\textwidth
    ]{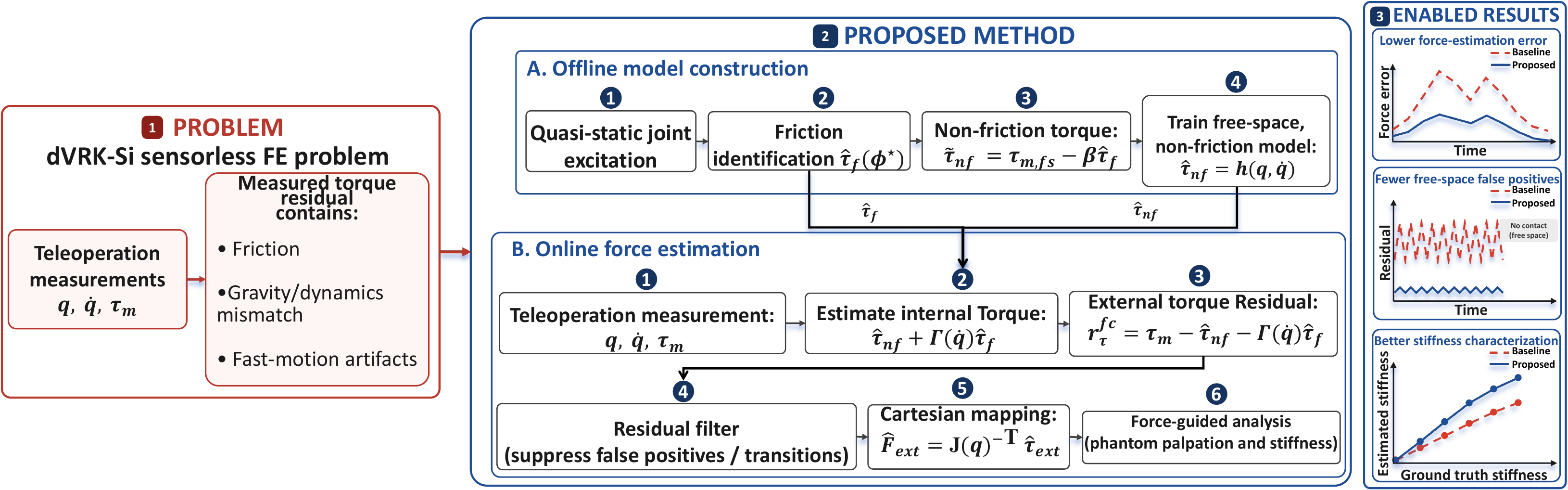}
    \caption{Overview of the proposed dVRK-Si force-estimation workflow. The method separates low-speed friction effects from high-speed false-positive and transition residuals, then combines friction compensation and causal residual filtering before Cartesian force mapping.}
    \label{fig:workflow}
\end{figure*}
	

	Prior work on the dVRK-Si investigated dithering to reduce the effect of friction on sensorless force estimation under static and quasi-static conditions \cite{Martuscelli2026Dithering}. This strategy is motivated by the principle that a low-level high-frequency excitation signal can reduce the effect of low-velocity friction nonlinearities on residual torque measurements, thus improving the observability of externally applied forces \cite{Stolt2015Dithering}. Although dithering can improve force estimation during low-speed motion, it introduces vibrations into the manipulator that may compromise system stability and longevity and does not compensate for residual torque errors during general dynamic motion. \revised{Conversely, at higher velocities in free space, generic smoothing such as a retrospective moving average can attenuate residual torque fluctuations, but these filters have no knowledge of when contact actually occurs and therefore cannot distinguish genuine contact transients from non-contact false positives~\cite{Yang2025TMRB}.} To the best of the authors’ knowledge, no existing method has addressed residual torque errors under both quasi-static and dynamic operating conditions on the dVRK-Si.
	
    This manuscript addresses these gaps through a unified formulation that improves sensorless force estimation across quasi-static and dynamic tool motion. Rather than increasing the complexity of the free-space torque model, the proposed approach separates friction-induced residual torques from the estimated interaction-induced residual torques under quasi-static conditions. Under dynamic conditions, we use a lightweight causal filter to attenuate motion-dependent residual fluctuations. Unlike generic smoothing, this filter adjusts its deadband according to joint speed: it widens the deadband during fast motion to attenuate motion-dependent residual fluctuations and narrows it at low speed to preserve sensitivity to small interaction forces. To maintain stable performance across both conditions, we combine friction compensation and filtering using a velocity-dependent weighting factor. Fig.~\ref{fig:workflow} summarizes how these components fit together. In particular, the main contributions of this work are:
	\begin{itemize}
		\item \revised{Identify friction-induced residuals as the dominant source of error at low speed and residual fluctuations as the dominant source of error at high-speed.}
		\item \revised{Develop a friction identification and compensation method for the dVRK-Si.}
		\item \revised{Combine friction compensation with a causal residual-filtering stage into a single pipeline, demonstrate the reduction in force estimation errors, and release the pipeline as an open-source package} 
	\end{itemize}	
	
	\section{Related Work}
	
	\subsection{Force Feedback and Sensorless Force Estimation}
	
	Haptic feedback in teleoperated surgery has been studied for more than two decades~\cite{Okamura2004Haptics}.
	On the dVRK, sensorless force estimation is commonly formulated as a residual estimation problem, in which external joint torque is computed as the difference between actuator-derived joint torque and estimated free-space joint torque. Existing methods primarily differ in how they estimate the free-space component. Early work developed analytical dynamics models using physically consistent and convex parameter-identification techniques~\cite{Fontanelli2017DVRKModeling,Wang2019DVRKDynamicID}. These models subsequently supported residual-based sensorless force estimation on the dVRK, but modeling system dynamics remains cumbersome~\cite{argin2024davinci}. Alternatively, learning-based methods reduce reliance on explicit physical models and can learn complex effects directly from data~\cite{Yilmaz2020NNForce,Wu2021LearnedCorrection,yang2024hybrid}. More recent work extended this framework to the dVRK-Si and reported substantially larger estimation errors, particularly for the first three patient-side manipulator joints~\cite{Yang2025TMRB,zhou2026towards}.
    
    Rather than proposing another free-space torque model, we improve the residual by accounting for the dominant error source in different operating regimes, which are friction at low speeds and transient artifacts during high-speed motion.
	
	\subsection{Friction Modeling and Compensation}
	
	In residual-based sensorless force estimation, any friction torque that is not accounted for in the free-space model is coupled into the external torque residual and may be falsely interpreted as contact force.
	This is important for the dVRK-Si, where the first three joints include substantial transmission friction and gravity loading.
    Previous dVRK dynamic identification studies modeled friction using time-invariant Coulomb, viscous, and offset terms because these parameters can be identified jointly with rigid-body dynamics through physically consistent and convex optimization frameworks~\cite{Fontanelli2017DVRKModeling,Wang2019DVRKDynamicID}. While suitable for dynamic model identification, such models do not capture hysteresis, pre-sliding displacement, or friction memory, limiting their ability to represent the transmission friction observed on the dVRK-Si~\cite{Armstrong1994FrictionSurvey,Olsson1998FrictionModels}.
	
    To better capture these nonlinear effects, numerous dynamic friction models have been proposed. The Dahl model introduces a single internal state to describe presliding hysteresis~\cite{Dahl1976SolidFriction}, whereas elastoplastic models introduce a purely elastic presliding regime and avoid the nonphysical drift associated with plastic presliding in Dahl-type models~\cite{Dupont2002Elastoplastic}. Mahvash \emph{et al.} investigated Dahl- and single-state elastic-model-based friction compensation for a prototype dVRK system, demonstrating that friction compensation for haptic teleoperation must preserve passivity to avoid injecting energy into the human--robot interaction~\cite{Mahvash2006ICRA,Mahvash2006CDC,Mahvash2007TRO}. Their work highlighted the importance of modeling hysteresis and presliding friction beyond static Coulomb--viscous models, although their objective was transparent haptic rendering rather than sensorless force estimation.

    Motivated by these observations, we investigate the generalized Maxwell-slip (GMS) model~\cite{AlBender2005GMS}. Whereas Dahl uses a single friction state and Mahvash \emph{et al.} combine single-state elastic models, GMS represents friction through multiple parallel elastic-slip elements governed by a velocity-dependent sliding law. This multi-state structure captures distributed presliding behavior, hysteresis with nonlocal memory, progressive slip, and sliding-regime dynamics~\cite{AlBender2005GMS,boegli2012smoothed,casanova2008friction,madsen2021adaptive}. These properties are relevant to external torque residual construction because friction-modeling errors can be misinterpreted as interaction torque, particularly near motion reversals~\cite{madsen2021adaptive}.     
	
	\subsection{Residual Filtering}
	
	After subtracting the estimated free-space torque, modeling errors and unmodeled disturbances can leave a nonzero external torque residual even when no contact occurs. When mapped to Cartesian force, this residual appears as external forces while the tool is in free space. We refer to such spurious free-space forces as false positives. 
 
    Previous dVRK-Si work applied moving-average filtering to smooth the estimated force, but the resulting delay degraded peak force estimation and did not suppress the false positives \cite{Yang2025TMRB}. Observer-based and Kalman methods provide causal approaches for filtering residuals and estimating unknown disturbances from robot dynamics~\cite{Hu2018DKF,Wahrburg2015KalmanMomentum,Han2022HOFTO, argin2024davinci}. However, neither approach explicitly rejects a small persistent residual during free-space motion. Deadband and deadzone techniques address this limitation by suppressing residuals below a selected threshold, although the threshold introduces a tradeoff between false-positive rejection and sensitivity to weak contact~\cite{astolfi2020stubborn,ma2020improved,ahmad2015adaptive}. We systematically evaluate previously proposed causal filters for false-positive suppression while preserving contact-force peaks in the dVRK-Si.
	
	\section{Methods}

    This section first formulates sensorless force estimation using joint-torque residuals and examines the residual errors under low- and high-speed motion. We then describe the proposed estimator, which combines friction compensation and causal filtering using a velocity-dependent weighting factor.
	
	\subsection{Torque Residual for Force Estimation}
	This work is adapted from the sensorless force estimation framework employed in previous studies \cite{Yilmaz2020NNForce,Wu2021LearnedCorrection,Yang2025TMRB}. The predicted free-space joint torque, $\hat{\boldsymbol{\tau}}_{\mathrm{fs}}$, is first subtracted from the measured joint torque, $\boldsymbol{\tau}_m$, to produce an external torque residual,  $\mathbf r_{\tau}$. This is mapped to a Cartesian force $\hat{\mathbf F}_{\mathrm{ext}}$ using the system's spatial Jacobian, $\mathbf J\!\left(\mathbf q\right)^{-\mathsf T}$ \cite{Yang2025TMRB}:
	\begin{equation}
\begin{aligned}
    \mathbf r_{\tau}(k)
    &=
    \boldsymbol{\tau}_m(k)
    -
    \hat{\boldsymbol{\tau}}_{\mathrm{fs}}(k), \\
    \hat{\mathbf F}_{\mathrm{ext}}(k)
    &=
    \mathbf J\!\left(\mathbf q(k)\right)^{-\mathsf T}
    \mathbf r_{\tau}(k),
\end{aligned}
\label{eq:sensorless_fe}
\end{equation}
	
\begin{figure}[t]
		\centering
		\includegraphics[width=0.75\columnwidth]{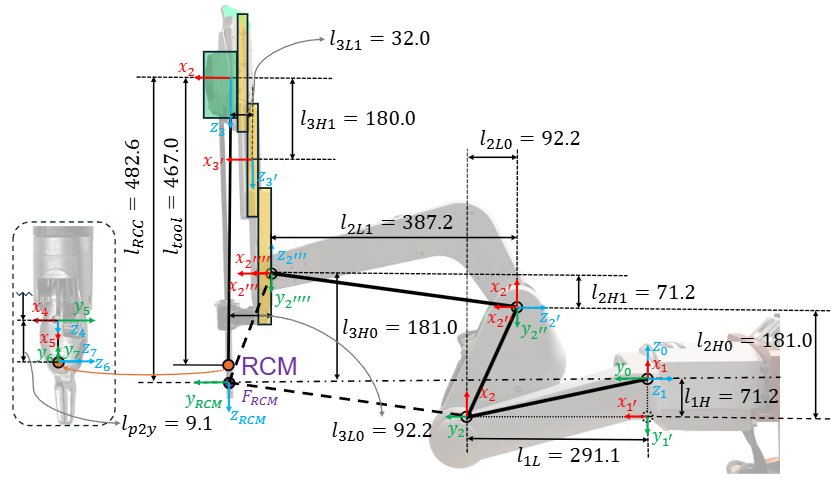}
		\caption{dVRK-Si PSM kinematics. Reproduced from~\cite{zhou2026towards}. \textcopyright~2026 IEEE.}
		\label{fig:dvrk_si_kinematics}
	\end{figure}

	Here, $k$ denotes the discrete-time sample, and the subscript $\mathrm{fs}$ denotes free space, with no tool-tip contact. Fig.~\ref{fig:dvrk_si_kinematics} shows the geometry of the dVRK-Si patient-side manipulator (PSM).
	We focus on the first three joints because they affect translational tip-force estimation the most in the considered workspace~\cite{Yang2025TMRB}. Following~\cite{Yang2025TMRB}, a long short-term memory (LSTM) estimator trained on free-space trajectories predicts the joint torque $\hat{\boldsymbol{\tau}}_{\mathrm{fs}}^{\mathrm{LSTM}}(k)$ from joint-position and velocity histories. The network architecture is described in Sec.~\ref{subsec:nonfriction_model}.

	The free-space LSTM is intended to capture repeatable gravity, inertial, frictional, and velocity-dependent effects represented in the training data. Nevertheless, prediction errors may remain because the network inputs and training trajectories do not fully represent all operating conditions. The torque residual can therefore be written as
    \begin{equation}
\begin{aligned}
    \mathbf r_{\tau}^{\mathrm{LSTM}}(k)
    &=
    \boldsymbol{\tau}_m(k)
    -
    \hat{\boldsymbol{\tau}}_{\mathrm{fs}}^{\mathrm{LSTM}}(k) \\
    &=
    \boldsymbol{\tau}_{\mathrm{ext}}(k)
    +
    \boldsymbol{\epsilon}_f(k)
    +
    \boldsymbol{\epsilon}_u(k)
\end{aligned}
\label{eq:decomposition}
\end{equation}
    where $\boldsymbol{\epsilon}_f$ denotes friction-related prediction error, $\boldsymbol{\epsilon}_u$ collects unmodeled dynamics and nondynamic effects.
    To examine whether these residual errors depend on the robot's motion state, we analyze the force-estimation problem across different velocity regimes.
	
	\subsection{Torque Residuals under Low- and High-Speed}
	
	During quasi-static motion, inertial contributions to $\boldsymbol{\epsilon}_u$ in Eq.~\eqref{eq:decomposition} are reduced, while presliding displacement and hysteresis can increase $\boldsymbol{\epsilon}_f$ near velocity reversals. We therefore hypothesize that the low-speed residual consists primarily of contact torque and friction-related prediction error. Because this error may be comparable to or larger than the contact torque, we use low-speed data to identify and evaluate friction models for the proximal joints.

    At higher speeds, unmodeled dynamics and controller transients contribute more to $\boldsymbol{\epsilon}_u$. These effects can produce short-duration force estimates during free-space motion and distort the estimated force near contact transitions. We therefore use high-speed teleoperation data to evaluate causal filters that suppress transient residuals without requiring a separate physical model for each source.
	
	The final estimator integrates these two components using a speed-dependent scaling factor. This factor emphasizes friction compensation during slow motion and progressively attenuates it as fast-motion transient effects become more prominent.
	
	\subsection{Proposed Estimator}

Throughout this section, $j\in{1,2,3}$ indexes the proximal PSM joints. Quantities indexed by $j$ are scalars, whereas bold symbols collect the corresponding quantities for all three joints. The subscripts $f$, $\mathrm{nf}$, and $\mathrm{fc}$ denote friction, non-friction, and friction compensated, respectively.

\begin{figure}[t]
		\centering
		\includegraphics[width=0.9\columnwidth]{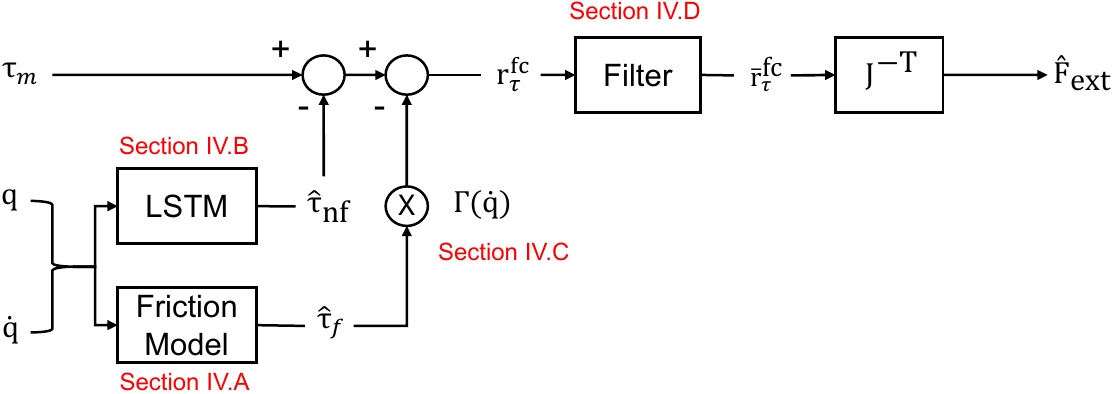}
		\caption{Simplified signal flow of the proposed force-estimation pipeline. Several friction models and residual filters are evaluated. The LSTM predicts $\hat{\boldsymbol{\tau}}_{\mathrm{nf}}$ from joint position and velocity using the training target in Eq.~\eqref{eq:nonfriction_training_torque}, and the filtered residual is mapped to Cartesian force through $\mathbf{J}^{-\mathrm{T}}$.}
		\label{fig:force_estimation_pipeline}
	\end{figure}

The proposed estimator combines a structured joint-friction model with a data-driven model of the remaining free-space torque, as shown in Fig.~\ref{fig:force_estimation_pipeline}. A friction model with parameter vector $\boldsymbol{\phi}_j$ is identified independently for each joint (see Section \ref{sec:friction}). Its torque prediction is denoted by $\hat{\tau}_{f,j}(k)$, and the three predictions are collected as $\hat{\boldsymbol{\tau}}_f(k) = [\hat{\tau}_{f,1}(k),\hat{\tau}_{f,2}(k),
\hat{\tau}_{f,3}(k)]^{\mathsf T}$. For each free-space training sample, the friction-reduced (non-friction) torque is
\begin{equation}
    \tilde{\boldsymbol{\tau}}_{\mathrm{nf}}(k)
    =
    \boldsymbol{\tau}_{m,\mathrm{fs}}(k)
    -\beta\,\hat{\boldsymbol{\tau}}_f(k),
    \label{eq:nonfriction_training_torque}
\end{equation}
where $\boldsymbol{\tau}_{m,\mathrm{fs}}(k)$ is the measured joint torque without tool-tip contact and $\beta\in[0,1]$ is a scalar subtraction gain. The tilde denotes the training target constructed by subtracting the scaled friction prediction from the measured free-space torque.

An LSTM is trained on this target to predict the non-friction free-space torque $\hat{\boldsymbol{\tau}}_{\mathrm{nf}}(k)$ from joint-position and velocity histories. During force estimation, the friction-compensated torque residual is
\begin{equation}
    \mathbf r_{\tau}^{\mathrm{fc}}(k)
    =
    \boldsymbol{\tau}_m(k)
    -
    \hat{\boldsymbol{\tau}}_{\mathrm{nf}}(k)
    -
    \boldsymbol{\Gamma}\!\left(\dot{\mathbf q}(k)\right)
    \hat{\boldsymbol{\tau}}_f(k),
    \label{eq:fric_comp_residual}
\end{equation}
where $\boldsymbol{\tau}_m(k)$ is the current measured joint torque and
$
    \boldsymbol{\Gamma}\!\left(\dot{\mathbf q}(k)\right)
    =
    \operatorname{diag}\!\left(
        \gamma_1(|\dot q_1(k)|),
        \gamma_2(|\dot q_2(k)|),
        \gamma_3(|\dot q_3(k)|)
    \right)
$
is the velocity-dependent friction-scaling matrix and $\gamma_j(|\dot q_j|)\in[0,1]$ is the scaling factor for each joint. 

The complete residual is processed before Cartesian mapping by a causal filtering operator $\mathcal P_{\boldsymbol{\psi}}\left(\cdot\right)$, where $\boldsymbol{\psi}$ contains its method-specific gains, thresholds, and other parameters:
\begin{equation}
    \bar{\mathbf r}_{\tau}^{\mathrm{fc}}(k)
    =
    \mathcal P_{\boldsymbol{\psi}}
    \left(
        \left\{
        \mathbf r_{\tau}^{\mathrm{fc}}(\ell)
        \right\}_{\ell=0}^{k}
    \right).
    \label{eq:causal_residual_filter}
\end{equation}
Because only samples with $\ell\leq k$ are used, the operator does not require future measurements. Following
Eq.~\eqref{eq:sensorless_fe}, the final Cartesian force estimate is
\begin{equation}
    \hat{\mathbf F}_{\mathrm{ext}}(k)
    =
    \mathbf J\!\left(\mathbf q(k)\right)^{-\mathsf T}
    \bar{\mathbf r}_{\tau}^{\mathrm{fc}}(k).
    \label{eq:filtered_force_estimate}
\end{equation}
 Note that filtering is applied to $\mathbf r_{\tau}^{\mathrm{fc}}$, rather than only to $\hat{\boldsymbol{\tau}}_{\mathrm{nf}}$, because measurement noise and friction-model error enter the estimate after all torque components are combined. 

Figure~\ref{fig:force_estimation_pipeline} summarizes the proposed sensorless force-estimation pipeline and indicates the processing stages described in the following sections.
	
\subsection{Friction Modeling and Identification}
\label{sec:friction}

For joint $j$, let
$\mathcal D_j=\{d_{n,j}\}_{n=1}^{N_j}$ denote its set of $N_j$
quasi-static free-space trajectories. The complete dataset is
$\mathcal D=\{\mathcal D_1,\mathcal D_2,\mathcal D_3\}$, where the
number of trajectories $N_j$ may differ across joints. Trajectory
$d_{n,j}$ is the joint-space position sequence
$
    d_{n,j}
    =
    \left[
        q_j^{(n)}(1),
        \ldots,
        q_j^{(n)}(\mathcal {K}_{n,j})
    \right]^{\mathsf T}
    \in\mathbb R^{\mathcal {K}_{n,j}},
$
where $\mathcal {K}_{n,j}$ is its number of samples and
$q_j^{(n)}(k)\in\mathbb R$ is the scalar position of joint $j$ at
sample $k$. The corresponding velocity and torque measurements are
recorded synchronously with this position sequence.

For each trajectory $d_{n,j}$, the friction-identification torque is
constructed as
\begin{equation}
    \tilde{\tau}_{f,j}^{(n)}(k)
    =
    \tau_{m,\mathrm{fs},j}^{(n)}(k)
    -
    \hat{\tau}_{\mathrm{dyn},j}^{(n)}(k),
    \label{eq:friction_identification_signal}
\end{equation}
where $\tau_{m,\mathrm{fs},j}^{(n)}(k)$ is the measured free-space
torque and $\hat{\tau}_{\mathrm{dyn},j}^{(n)}(k)$ is the model-based
estimate of the non-friction dynamic torque obtained using~\cite{zhou2026towards}. Because the identification trajectories are quasi-static, inertial effects are small and
$\hat{\tau}_{\mathrm{dyn},j}^{(n)}(k)$ is dominated by gravity.
Consequently, we treat $\tilde{\tau}_{f,j}^{(n)}(k)$ as a
friction-dominated torque and use it for friction modeling and identification. 

We evaluate five candidate friction models. The regularized
Coulomb--viscous--offset and piecewise-linear Coulomb models are
memoryless functions of joint velocity. The Dahl and single-state
elastic models each introduce one internal state. The generalized
Maxwell-slip (GMS) model uses multiple internal states to represent
distributed presliding behavior.

For each joint $j$, the available identification sequences are
$q_j^{(n)}(k)$, $\dot q_j^{(n)}(k)$, and
$\tilde{\tau}_{f,j}^{(n)}(k)$. The unknown parameters of a candidate
model are collected in the joint-specific vector
$\boldsymbol{\phi}_j$. Given $\boldsymbol{\phi}_j$, let
$\hat{\tau}_{f,j}^{(n)}(k;\boldsymbol{\phi}_j)$ denote the friction
torque predicted at sample $k$ of trajectory $d_{n,j}$. For the
state-dependent models, this prediction also depends on internal
states propagated along the trajectory from prescribed initial
conditions. These states are not independent optimization variables.

The parameters are identified by
\begin{equation}
\begin{aligned}
    \boldsymbol{\phi}_j^*
    =
    \arg\min_{\boldsymbol{\phi}_j}
    \sum_{n=1}^{N_j}
    \sum_{k=1}^{\mathcal {K}_{n,j}}
    \rho\!\left(
        \left[
            \frac{
                \tilde{\tau}_{f,j}^{(n)}(k)
                -
                \hat{\tau}_{f,j}^{(n)}
                (k;\boldsymbol{\phi}_j)
            }{
                s_{n,j}
            }
        \right]^2
    \right),
\end{aligned}
\label{eq:fitobjective}
\end{equation}
where $s_{n,j}>0$ scales the residuals of trajectory $d_{n,j}$ so that trajectories with different torque magnitudes contribute comparably to the objective. The soft $\ell_1$ loss
$\rho(z)=2(\sqrt{1+z}-1)$ reduces the influence of isolated outlier
samples. The parameter vector $\boldsymbol{\phi}_j^*$ is obtained
using robust nonlinear least-squares optimization. Subsequently,
$\hat{\tau}_{f,j}(k)$ denotes the output of the fitted model evaluated
using $\boldsymbol{\phi}_j^*$.

Table~\ref{tab:friction_models} summarizes the fitted parameters and
internal states of all five models. For readability, the joint and
sample indices are omitted from the model definitions below. Thus,
$q$, $\dot q$, and $\hat{\tau}_f$ denote $q_j(k)$,
$\dot q_j(k)$, and $\hat{\tau}_{f,j}(k)$ for an arbitrary joint and
sample. All fitted parameters remain joint-specific.

\subsubsection{Static and Regularized Coulomb Models}

The first memoryless baseline is a regularized
Coulomb--viscous--offset model:
\begin{equation}
    \hat{\tau}_f
    =
    F_c\tanh\!\left(\frac{\dot q}{v_s}\right)
    +F_v\dot q+F_o,
    \label{eq:coulomb}
\end{equation}
where $F_c$ is the Coulomb torque magnitude, $F_v$ is the viscous
coefficient, $F_o$ is a constant torque offset, and $v_s>0$ determines
the smoothness of the zero-velocity transition
\cite{zhou2026towards}.

The second baseline uses a Karnopp-style piecewise-linear transition
around zero velocity \cite{Karnopp1985StickSlip}. Let
\begin{equation}
    \operatorname{sat}(x)
    =
    \begin{cases}
        x, & |x|<1,\\
        \operatorname{sgn}(x), & |x|\geq1,
    \end{cases}
\end{equation}
\begin{equation}
    \hat{\tau}_f
    =
    F_c\operatorname{sat}\!\left(\frac{\dot q}{v_{\mathrm{sat}}}\right)
    +F_v\dot q+F_o.
\end{equation}
Both models are memoryless and therefore cannot reproduce hysteresis
across velocity reversals.

\subsubsection{Dahl Model}

The Dahl model represents friction using the internal displacement
state $z$:
\begin{align}
    \dot z
    &=
    \dot q-\frac{\sigma_0|\dot q|}{F_c}z,
    \label{eq:dahlstate}\\
    \hat{\tau}_f
    &=
    \sigma_0z+F_v\dot q+F_o,
    \label{eq:dahlforce}
\end{align}
where $\sigma_0>0$ is the presliding stiffness. The state is
initialized as $z=0$ at the beginning of each identification
trajectory and subsequently propagated by
Eq.~\eqref{eq:dahlstate}. The model represents presliding hysteresis
and memory using a single internal state
\cite{Dahl1976SolidFriction,Mahvash2006CDC,Mahvash2006ICRA}.

\subsubsection{Single-State Elastic Model}

The single-state elastic model consists of a spring and slider in
series and is a special case of the elastoplastic formulation
\cite{Dupont2002Elastoplastic,Mahvash2007TRO}. Its internal state
$p_s$ denotes the slider reference position, and
$e=q-p_s$ is the elastic displacement. At each sample, the updated
state $p_s^+$ is
\begin{align}
    e &= q-p_s, \nonumber\\
    p_s^+
    &=
    \begin{cases}
        q-\operatorname{sgn}(e)\delta/2,
            & |e|>\delta/2,\\
        p_s, & |e|\leq\delta/2,
    \end{cases}
    \label{eq:elasticstate}\\
    \hat{\tau}_f
    &=
    \frac{2F_c}{\delta}(q-p_s^+)
    +F_v\dot q+F_o,
    \label{eq:elasticforce}
\end{align}
where $\delta>0$ is the fitted width of the elastic presliding region.
The state is initialized as $p_s=q$ at the beginning of each
trajectory. When $|e|$ exceeds $\delta/2$, the slider reference is
updated so that the elastic friction torque saturates at
$\pm F_c$.

\subsubsection{Generalized Maxwell-Slip Model}

The constrained GMS implementation represents friction using $m$
parallel elastic-slip elements \cite{AlBender2005GMS}. The number of
elements $m$, normalized force weights $a_i$, and relative slip
distances $\bar{\delta}_i$ are fixed before identification, with
$a_i>0$, $\sum_{i=1}^{m}a_i=1$, and $\bar{\delta}_i>0$. Consequently,
they are known model-design quantities rather than fitted parameters.

For element $i$, the Coulomb torque allocation $F_i$, slip distance
$\delta_i$, and stiffness $\kappa_i$ are
    $F_i=a_iF_c,\,\,
    \delta_i=\delta_{\mathrm{GMS}}\bar{\delta}_i,
    \,\,
    \kappa_i=\frac{F_i}{\delta_i}.$
The internal state $p_i$ denotes the slider reference position, and
$e_i=q-p_i$ is the corresponding elastic displacement. Its updated
value is
\begin{align}
    e_i &= q-p_i, \nonumber\\
    p_i^+
    &=
    \begin{cases}
        q-F_i/\kappa_i, & \kappa_i e_i>F_i,\\
        q+F_i/\kappa_i, & \kappa_i e_i<-F_i,\\
        p_i, & |\kappa_i e_i|\leq F_i.
    \end{cases}
    \label{eq:gmsstate}
\end{align}
The resulting friction estimate is
\begin{equation}
    \hat{\tau}_f
    =
    \sum_{i=1}^{m}\kappa_i(q-p_i^+)
    +F_v\dot q+F_o.
    \label{eq:gmsforce}
\end{equation}
Each slider state is initialized as $p_i=q$ at the beginning of an
identification trajectory. The fitted GMS parameters are the total
Coulomb magnitude $F_c$, global slip scale
$\delta_{\mathrm{GMS}}$, viscous coefficient $F_v$, and offset $F_o$.
Table~\ref{tab:hysteresis_params} reports
$\delta_{\mathrm{GMS}}$ rather than the derived element parameters
$F_i$, $\delta_i$, and $\kappa_i$.

\begin{table}[t]
    \centering
    \caption{Friction models, fitted per-joint parameters, and internal
    states. Only the quantities in the second column are optimized.}
    \label{tab:friction_models}
    \scriptsize

    \begin{tabular}{
        @{}
        >{\raggedright\arraybackslash}p{0.13\columnwidth}
        >{\raggedright\arraybackslash}p{0.34\columnwidth}
        >{\raggedright\arraybackslash}p{0.43\columnwidth}
        @{}
    }
        \toprule
        \textbf{Model}
        & \textbf{Fitted $\boldsymbol{\phi}_j$}
        & \textbf{State and representation} \\
        \midrule

        Regularized Coulomb
        &
        $\left[
        F_{c,j}, F_{v,j}, F_{o,j}, v_{s,j}
        \right]^{\mathsf T}$
        &
        No state; smooth memoryless transition. \\

        \midrule

        Piecewise Coulomb
        &
        $\left[
        F_{c,j}, F_{v,j}, F_{o,j}, v_{\mathrm{sat},j}
        \right]^{\mathsf T}$
        &
        No state; piecewise-linear memoryless transition. \\

        \midrule

        Dahl
        &
        $\left[
        F_{c,j}, \sigma_{0,j}, F_{v,j}, F_{o,j}
        \right]^{\mathsf T}$
        &
        State $z_j$; single-state presliding hysteresis. \\

        \midrule

        Single-state elastic
        &
        $\left[
        F_{c,j}, \delta_j, F_{v,j}, F_{o,j}
        \right]^{\mathsf T}$
        &
        State $p_{s,j}$; elastic presliding followed by saturated slip. \\

        \midrule

        Constrained GMS
        &
        $\left[
        F_{c,j}, \delta_{\mathrm{GMS},j},
        F_{v,j}, F_{o,j}
        \right]^{\mathsf T}$
        &
        States $p_{1,j}, \ldots, p_{m,j}$; distributed presliding.
        Fixed $m$, $a_i$, and $\bar{\delta}_i$. \\

        \bottomrule
    \end{tabular}
\end{table}
	
	
\subsection{Non-friction Free-Space Torque Modeling}
\label{subsec:nonfriction_model}

After identifying $\hat{\boldsymbol{\tau}}_f$, we construct the friction-separated training target $\tilde{\boldsymbol{\tau}}_{\mathrm{nf}}$ using Eq.~\eqref{eq:nonfriction_training_torque}. Following the LSTM-based torque-estimation approach in~\cite{Yang2025TMRB}, we use a separate network for each modeled joint, with positions and velocities from all six joints as inputs. In the final force-estimation experiments, each network contains one LSTM layer with 64 hidden units, followed by a 32-unit fully connected layer with ReLU activation and a scalar output with tanh activation. The output is rescaled to physical joint-effort units.

The nominal and friction-separated models share this architecture and the same kinematic inputs; their training targets are measured free-space torque and the friction-separated torque, respectively. The estimate $\hat{\boldsymbol{\tau}}_{\mathrm{nf}}(k)$ is intended to represent gravity and other repeatable non-friction contributions contained in the free-space training data. Training settings and parameter ablations are described in Sec.~\ref{subsec:free_space_torque_models}.

During force estimation, this non-friction estimate and the velocity-scaled friction estimate are subtracted from the measured torque according to Eq.~\eqref{eq:fric_comp_residual}. The resulting residual is subsequently filtered and mapped to Cartesian force.
	
\subsection{Velocity-Dependent Friction Scaling}

The friction models are identified from quasi-static trajectories, which do not establish their accuracy during faster motion. We therefore emphasize friction compensation at low speeds and attenuate it as joint speed increases. To provide a bounded, continuous transition between these regimes, we choose a decreasing logistic function for the joint-wise scaling factor:
\begin{equation}
    \gamma_j(k)
    =
    \frac{1}
    {1+\exp\!\left(
        \frac{
            |\dot q_j(k)|-\dot q_{\mathrm{ref},j}
        }{
            c_\gamma\dot q_{\mathrm{ref},j}
        }
    \right)},
    \label{eq:velocity_scale}
\end{equation}
where $\dot q_j(k)$ is the measured velocity of joint $j$ at sample $k$, $\dot q_{\mathrm{ref},j}>0$ is its reference speed,
and $c_\gamma>0$ is a dimensionless transition-width parameter. The reference speed has the same units as $\dot q_j$, and smaller $c_\gamma$ produces a sharper transition.

The scaling factor equals $0.5$ at the reference speed and decreases toward zero as speed increases. At zero speed, its value is $[1+\exp(-1/c_\gamma)]^{-1}$, which is close to one for sufficiently small $c_\gamma$. These factors form the diagonal entries of $\boldsymbol{\Gamma}(\dot{\mathbf q}(k))$ in Eq.~\eqref{eq:fric_comp_residual}.

\subsection{Residual Filtering}

As joint speed increases, the scaling factor attenuates the friction correction, but errors from unmodeled dynamics and controller transients may still remain in $\mathbf r_{\tau}^{\mathrm{fc}}$. These errors can produce false-positive force estimates during fast free-space motion, meaning that the estimator reports a nonzero external force even
when no contact is present. They can also distort force estimates during contact transitions. We therefore complement friction compensation with causal residual filtering before Cartesian force mapping.

\subsubsection{First-Order Exponential Moving Average (EMA) Filter}

As a baseline, we use a first-order low-pass filter to attenuate rapid
residual fluctuations while retaining more slowly varying torque
components. For joint $j$, let $r_{\tau,j}^{\mathrm{fc}}$ denote the
input residual from Eq.~\eqref{eq:fric_comp_residual} and
$\bar r_{\tau,j}^{\mathrm{fc}}$ its filtered output. The response
gains $K_j>0$, with units of inverse seconds. 

In continuous time $t$, the filter is
$
    \dot{\bar r}_{\tau,j}^{\mathrm{fc}}(t)
    =
    K_j\left[
        r_{\tau,j}^{\mathrm{fc}}(t)
        -
        \bar r_{\tau,j}^{\mathrm{fc}}(t)
    \right],
$
where the dot denotes differentiation with respect to time.
Smaller gains provide stronger smoothing but introduce more delay
and may attenuate force estimates.

For the discrete implementation, let $t_k$ be the acquisition time
of sample $k$ and $\Delta t_k=t_k-t_{k-1}>0$ the sampling interval.
The corresponding EMA weight is
\begin{equation}
    \alpha_j(k)
    =
    1-\exp\!\left(-K_j\Delta t_k\right),
    \label{eq:ema_weight}
\end{equation}
where $\alpha_j(k)\in(0,1)$ determines the contribution of the
current input. For $k\geq1$, the filtered residual is updated as
\begin{equation}
\begin{aligned}
    \bar r_{\tau,j}^{\mathrm{fc}}(k)=
    \left[1-\alpha_j(k)\right]
    \bar r_{\tau,j}^{\mathrm{fc}}(k-1) +
    \alpha_j(k)r_{\tau,j}^{\mathrm{fc}}(k).
\end{aligned}
    \label{eq:residual_ema}
\end{equation}
The update combines the previous filtered output with the current
residual and requires no future samples. The three filtered
components form $\bar{\mathbf r}_{\tau}^{\mathrm{fc}}(k)$ for
Cartesian mapping in Eq.~\eqref{eq:filtered_force_estimate}.
Although EMA attenuates rapid fluctuations, it does not reject a
persistent residual bias, motivating the threshold-based methods
described below.
	
\subsubsection{Smoothed-Deadband EMA Filter}

To reduce non-contact false positives more directly,we apply a smoothed deadband before the EMA update
\cite{astolfi2020stubborn,ma2020improved,ahmad2015adaptive}. For joint $j$, the input is the friction-compensated residual
$r_{\tau,j}^{\mathrm{fc}}(k)$ from
Eq.~\eqref{eq:fric_comp_residual}. Let $
\Delta r_{\tau,j}(k)
=
r_{\tau,j}(k)-r_{\tau,j}(k-1)
$ denote the first difference of the residual in the corresponding
free-space training data. The residual-noise scale is estimated as
\begin{equation}
{\small
\begin{aligned}
\sigma_{r,j}
=
\frac{1}{\sqrt{2}}
\max\Bigg\{&
1.4826\,
\underset{k}{\operatorname{median}}
\left|
\Delta r_{\tau,j}(k)
-
\underset{\ell}{\operatorname{median}}
\Delta r_{\tau,j}(\ell)
\right|,
\\[-0.5mm]
&
0.35
\sqrt{
\frac{1}{N}
\sum_{k=1}^{N}
\Delta r_{\tau,j}^{2}(k)
}
\Bigg\}.
\end{aligned}
}
\label{eq:residual_noise_scale}
\end{equation}
with a small numerical floor to avoid a zero scale. Although the filter recursion is causal, estimating $\sigma_{r,j}$
from the complete test recording would make the overall processing pipeline noncausal. We instead calculate $\sigma_{r,j}$ from the corresponding free-space training residuals and hold it fixed during testing. For each trained free-space estimator, $\sigma_{r,j}$ is calculated once from its training residuals and is then held fixed for all test
recordings processed by that estimator.

We use this quantity to set the
baseline deadband threshold:
\begin{equation}
    b_j
    =
    c_{\mathrm{db}}c_j\sigma_{r,j},
    \label{eq:deadband_scale}
\end{equation}
where $c_{\mathrm{db}},c_j\in\mathbb R_{>0}$ are dimensionless scalar
tuning parameters. The global multiplier $c_{\mathrm{db}}$ controls
the overall suppression level, while $c_j$ allows adjustment for
each joint. These multipliers are selected by manual trial-and-error
tuning.

Let $w_j(k)\in(0,1)$ denote the smoothed deadband weight and
$c_w\in\mathbb R_{>0}$ its dimensionless transition-width parameter.
We choose
\begin{equation}
    w_j(k)
    =
    \frac{1}
    {1+\exp\!\left(
        -\frac{
            |r_{\tau,j}^{\mathrm{fc}}(k)|-b_j
        }{
            c_w b_j
        }
    \right)}.
    \label{eq:smooth_deadband_gate}
\end{equation}
The weight equals $0.5$ at the threshold, and smaller $c_w$
produces a sharper transition. The intermediate residual after
deadband attenuation, denoted by $r_{\tau,j}^{\mathrm{db}}(k)$, is
    $r_{\tau,j}^{\mathrm{db}}(k)
    =
    w_j(k)r_{\tau,j}^{\mathrm{fc}}(k).$
The same EMA update is then applied to
$r_{\tau,j}^{\mathrm{db}}(k)$. When this filter is selected,
$\bar r_{\tau,j}^{\mathrm{fc}}(k)$ denotes its final output,
consistent with the filtered residual used for Cartesian mapping:
\begin{equation}
\begin{aligned}
    \bar r_{\tau,j}^{\mathrm{fc}}(k)=
    \left[1-\alpha_j(k)\right]
    \bar r_{\tau,j}^{\mathrm{fc}}(k-1) +
    \alpha_j(k)r_{\tau,j}^{\mathrm{db}}(k),
\end{aligned}
    \label{eq:sd_ema}
\end{equation}
where $\alpha_j(k)$ is the EMA weight defined in
Eq.~\eqref{eq:ema_weight}. The deadband attenuates small residuals,
including persistent free-space errors, while the EMA smooths rapid
fluctuations in the remaining signal.

A fixed threshold creates a tradeoff: increasing it suppresses more
free-space residuals but also attenuates weak contact signals.
To preserve sensitivity during slow contact while accommodating
larger residual artifacts during fast motion, we extend the filter
by making its threshold depend on proximal-joint speed.

Let $\mu(k)\in(0,1)$ denote a scalar motion score, defined as
\begin{equation}
    \mu(k)
    =
    \max_{i\in\{1,2,3\}}
    \left[
        \frac{1}
        {1+\exp\!\left(
            -\frac{
                |\dot q_i(k)|-\dot q_{\mathrm{ref},i}
            }{
                c_s\dot q_{\mathrm{ref},i}
            }
        \right)}
    \right],
    \label{eq:motion_score}
\end{equation}
where $i$ indexes the proximal joints,
$\dot q_{\mathrm{ref},i}$ is the reference speed defined in
Eq.~\eqref{eq:velocity_scale}, and $c_s\in\mathbb R_{>0}$ is a
dimensionless scalar controlling the transition width.
The maximum allows fast motion of any proximal joint to increase
the score.

The motion-dependent threshold is
\begin{equation}
    b_j(k)
    =
    b_j\left[1+c_m\mu(k)\right],
    \label{eq:motion_scaled_deadband}
\end{equation}
where $c_m\in\mathbb R_{\geq0}$ is a dimensionless scalar controlling
the threshold increase. Setting $c_m=0$ recovers the fixed-threshold
filter. For $c_m>0$, increasing joint speed raises the thresholds
and strengthens residual attenuation. At low speeds, the thresholds
remain close to their baseline values when $c_s$ is sufficiently
small.

For this motion-dependent variant, $b_j(k)$ replaces $b_j$ in
Eq.~\eqref{eq:smooth_deadband_gate}; the subsequent deadband and
EMA updates remain the same.
	
\subsubsection{Kalman Residual Filter}
	
For comparison, a scalar random-walk Kalman filter is applied independently to each joint residual~\cite{DurbinKoopman2012}. Its state $x_j(k)$ is the filtered residual and follows a random walk: $x_j(k)=x_j(k-1)+\eta_j(k)$, $r_{\tau,j}(k)=x_j(k)+\nu_j(k)$, with $\eta_j(k)\sim\mathcal N(0,Q_j)$ and $\nu_j(k)\sim\mathcal N(0,R_j)$. Both covariances are set from the residual noise scale $\sigma_{r,j}$ of Eq.~\eqref{eq:residual_noise_scale}: $R_j=\sigma_{r,j}^2$ and $Q_j=(c_{\mathrm{kf}}\sigma_{r,j})^2$, where $c_{\mathrm{kf}}>0$ is the ratio of process to measurement noise standard deviation and the filter's only free parameter. This is the local level model, so the filter converges to a first-order recursion with steady-state gain~\cite[Section 2.11]{DurbinKoopman2012}:
\begin{equation}
    \bar K=\tfrac{1}{2}\big(\sqrt{c_{\mathrm{kf}}^{4}+4c_{\mathrm{kf}}^{2}}-c_{\mathrm{kf}}^{2}\big).
    \label{eq:kf_gain}
\end{equation}
Because $Q_j$ and $R_j$ share the factor $\sigma_{r,j}^2$, this gain depends only on $c_{\mathrm{kf}}$ and is therefore identical for every joint. The recursion is causal, giving the filtered residual $\hat r_{\tau,j}^{\mathrm{KF}}(k)=\hat x_j(k\,|\,k)$.

    \section{Experiments}

    \subsection{Testbed and Reference Measurements}

\begin{figure}[t]
	\centering
	\includegraphics[width=0.8\columnwidth]{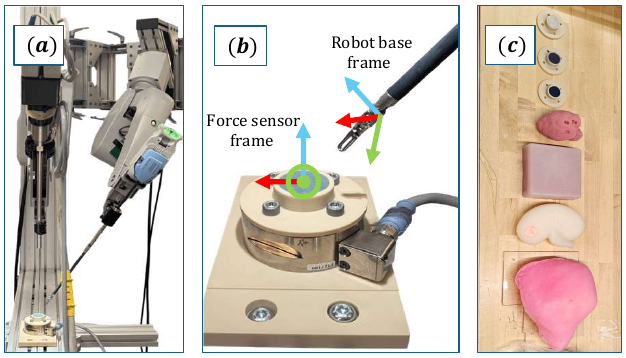}
	\caption{\revised{dVRK-Si palpation testbed. (a) The dVRK-Si PSM approaching the force/torque sensor and phantom fixture. (b) The force/torque sensor in the final stiffness-test configuration, mounted flat with the instrument approaching from above; the sensor provides the reference contact force. (c) The seven silicone phantoms and calibration fixtures used in the palpation experiments.}}
	\label{fig:stiffness_setup}
\end{figure}

We conduct experiments with dVRK-Si PSMs, using the first three
joints for translational force estimation. An external Gamma
six-axis force/torque sensor (ATI Industrial Automation, Apex, NC,
USA) provided the ground-truth contact force for performance
evaluation. To compare the estimated and measured Cartesian forces, we expressed both in the sensor coordinate frame. The rotational registration between the PSM base
frame and the sensor frame was determined from the mounting
geometry.
Figure~\ref{fig:stiffness_setup} shows the palpation testbed,
sensor fixture, and silicone phantoms.

\subsection{Datasets}

We collected all datasets used in this study on the dVRK-Si.
Table~\ref{tab:experiment_datasets} summarizes their contents
and roles in identification, training, parameter selection,
and evaluation. For friction identification and LSTM training,
data were partitioned by complete trajectory, so samples from
the same trajectory were not shared between training and
validation. 

\begin{table}[t]
\caption{Datasets for the experiments.}
\label{tab:experiment_datasets}
\centering
\scriptsize
\renewcommand{\arraystretch}{1.25}

\begin{tabularx}{\columnwidth}{
    >{\bfseries\raggedright\arraybackslash}p{0.26\columnwidth}
    >{\raggedright\arraybackslash}X
    >{\raggedright\arraybackslash}p{0.28\columnwidth}
}
\hline
\textbf{Dataset}
& \centering\arraybackslash\textbf{Contents}
& \centering\arraybackslash\textbf{Purpose} \\
\hline

Friction free-space sweeps &
45 trajectories, with 8, 29, and 8 for joint J1--J3 &
Friction fitting and held-out validation \\
\hline

Free-space motion &
9 non-contact trajectories: 6 training and 3 validation &
LSTM training and validation; fixing $\sigma_{r,j}$ \\
\hline

Slow contact &
6 slow contact trials &
Friction-compensation evaluation \\
\hline

Filter development &
1 teleoperated contact trial &
Filter comparison and base-parameter tuning \\
\hline

Hybrid teleoperation &
1 trial with slow contact, fast free-space motion, and contact transitions &
Combined-pipeline tuning and evaluation \\
\hline

Phantom palpation &
11 trials across 7 silicone phantoms &
Force and stiffness evaluation \\
\hline

\end{tabularx}
\end{table}

\subsection{Friction Identification}

We collected free-space joint-space trajectories with repeated
velocity reversals to identify friction in J1--J3. Table~\ref{tab:friction_starting_configs} summarizes the prescribed starting configurations.
\begin{table}[hbtp]
\centering
\caption{Prescribed starting configurations for friction-identification sweeps. Listed values specify acquisition settings, not a complete factorial set of recorded trajectories. Angles are in degrees and insertion is in meters.}
\label{tab:friction_starting_configs}
\footnotesize
\renewcommand{\arraystretch}{1.2}
\begin{tabularx}{\columnwidth}{@{}l >{\raggedright\arraybackslash}X >{\raggedright\arraybackslash}X c@{}}
\toprule
Excited joint & $q_1$ ($^{\circ}$) & $q_2$ ($^{\circ}$) & $q_3$ (m) \\
\midrule
J1 & $\{-90,-45,0,$\newline$45,90\}$ & $\{-30,0,30\}$ & $0.12$ \\
J2 & $\{-45,0,45,90\}$ & $\{-40,-30,-20,$\newline$0,20,30,40\}$ & $0.12$ \\
J3 & $\{0,45,90\}$ & $0$ & $\{0.06,0.12\}$ \\
\bottomrule
\end{tabularx}
\end{table}
The broader configuration and speed coverage for J2 was motivated by its coupled mechanical structure. J2 drives the multi-link RCM mechanism shown in Fig.~\ref{fig:dvrk_si_kinematics}~\cite{zhou2026towards}, where friction contributions from multiple articulations may vary with arm configuration.

Repeated velocity reversals were included to characterize presliding
and hysteresis behavior. Each friction model was fitted to the
pooled trajectories using a single parameter set per joint.
The complete sweeps had approximately 12\,s cycles, and measured
joint states were recorded at approximately 99.3\,Hz.

For GMS, the number of elements was fixed empirically at $m=5$ to
represent multiple slip scales with a limited number of internal
states. The normalized weights were
$\mathbf a=[0.40,0.25,0.17,0.11,0.07]^{\mathsf T}$, and the relative
slip distances were
$\bar{\boldsymbol\delta}=[0.20,0.55,1.30,3.20,8.00]^{\mathsf T}$.
These settings were shared across joints; only $F_c$,
$\delta_{\mathrm{GMS}}$, $F_v$, and $F_o$ were fitted for each joint.
The element count and relative distributions were fixed design
choices, not outcomes of a model-order optimization.
The fitted parameters are listed in
Appendix~\ref{app:hysteresis_params}.

\subsection{Free-Space Torque Models}
\label{subsec:free_space_torque_models}

For the final force-estimation experiments, the nominal and friction-separated LSTMs used the same six non-contact training trajectories and three non-contact validation trajectories. Both models received joint-position and velocity sequences and were trained for 4000 epochs with identical architectures and optimizer settings. The nominal model was trained on measured free-space torque, whereas the friction-separated model was trained on the target in Eq.~\eqref{eq:nonfriction_training_torque} for J1--J3, using the identified GMS friction model of Eq.~\eqref{eq:gmsforce}.

The subtraction gain $\beta$ controls how much of the identified friction torque is removed from the training target. Setting $\beta=0$ gives the nominal training target, whereas $\beta=1$ subtracts the full friction estimate. Training uses contiguous sequences of $w$ samples. The joint-specific scale factor $\tau_{\mathrm{s},j}>0$ converts the normalized network output to physical joint effort. Because the insertion joint spans a much larger joint-effort range than the revolute joints, its scale factor $\tau_{\mathrm{s},3}$ is set separately.

An exploratory J3 retraining study evaluated the effects of $\beta$, $w$, and $\tau_{\mathrm{s},3}$ using a 128-unit two-layer LSTM. Its results are reported in Table~\ref{tab:fric_sep_ablation}, with the previously trained nominal estimator of \cite{Yang2025TMRB} reported separately as a reference. The final force-estimation experiments used the 64-unit one-layer architecture described in Sec.~\ref{subsec:nonfriction_model}, with fixed settings listed in Table~\ref{tab:final_model_settings}.

We use the following estimator names throughout the experiments. \emph{Nominal LSTM} is trained on measured free-space torque. \emph{Friction-separated LSTM} is trained on the friction-separated target and forms the residual $\mathbf r_{\tau}^{\mathrm{sep}}(k)=\boldsymbol{\tau}_m(k)-\hat{\boldsymbol{\tau}}_{\mathrm{nf}}(k)$, without explicit friction correction or residual filtering. \emph{GMS} uses the friction-separated LSTM and adds the full GMS friction prediction without filtering. \emph{SD-EMA} applies smoothed-deadband EMA filtering to the nominal LSTM residual, without explicit friction compensation. \emph{Combined} denotes the combined estimator, a velocity-scaled GMS compensation followed by motion-dependent SD-EMA filtering. The same identified GMS parameters are used to construct the friction-separated training target and to compute friction during force estimation.

\subsection{Force-Estimation Evaluation}

\subsubsection{Low-Speed Contact}

Six low-speed trials were used to evaluate friction compensation:
one teleoperated trial and five automatically commanded trials. The
teleoperated trial captured operator-dependent motion representative
of manual operation, whereas the automatically commanded trials
provided smoother and more repeatable contact for
controlled comparison.

\subsubsection{Residual Filtering and Hybrid Teleoperation}

A teleoperated contact trajectory was used to evaluate causal
post-processing of the torque residual. Friction
compensation was omitted to isolate the effect of residual filtering.
The evaluated conditions included no filtering, first-order EMA and
Kalman filtering, and smooth-deadband variants.

The combined estimator was then evaluated on a hybrid trial containing slow contact, fast free-space motion, and free-space/contact transitions, so that the estimator must preserve contact force and suppress non-contact false positives within the same recording. This trial was collected with a separate dVRK-Si PSM in an approximately $45^\circ$ tilted mounting configuration. The comparison included the nominal LSTM, GMS, SD-EMA, and the combined estimator, as defined in Sec.~\ref{subsec:free_space_torque_models}. For the standalone filter comparison, the input is the nominal
LSTM residual $\mathbf r_{\tau}^{\mathrm{LSTM}}(k)$ from
Eq.~\eqref{eq:decomposition}. In the combined estimator, the filter
instead processes the friction-compensated residual
$\mathbf r_{\tau}^{\mathrm{fc}}(k)$ from
Eq.~\eqref{eq:fric_comp_residual}.

The base filter parameters $c_{\mathrm{db}}$, $c_j$, $c_w$, $K_j$, and the Kalman noise ratio $c_{\mathrm{kf}}$ were selected by manual trial-and-error tuning on the filter-development recording and subsequently held fixed. The velocity-dependent friction-scaling settings and motion-dependent deadband settings were selected through a finite grid search that included the hybrid recording. Consequently, the hybrid results represent performance on data used during parameter selection, rather than an independent evaluation of generalization. The selected settings are reported in Table~\ref{tab:final_filter_settings}.


\subsubsection{Phantom Palpation}

We play the same prescribed, automatically commanded trajectory to palpate on seven silicone phantoms using the dVRK-Si PSM, as shown in Fig.~\ref{fig:stiffness_setup}(c). We secure the cup-shaped phantoms in matching fixtures, while we place the remaining phantoms directly on the force/torque sensor without rigid fixation.

Following the force--displacement palpation framework of~\cite{Yilmaz2020NNForce}, we evaluate whether the estimated forces
preserve differences in relative phantom stiffness. These palpations predominantly involve slow contact, where friction correction is expected to be the main contribution. We compare the nominal LSTM, the friction-separated LSTM alone, and the combined estimator to determine whether changing the training target alone is sufficient for accurate force--displacement and relative-stiffness estimates. Standalone GMS and SD-EMA conditions are omitted from this application study because their individual contributions are evaluated in the low-speed contact and hybrid experiments.

\subsection{Evaluation Metrics}

We report force estimation error using force-magnitude RMSE and force-vector RMSE. For an evaluation index set $\mathcal{T}$, let $\mathbf{F}_{\mathrm{ref}}(k)\in\mathbb{R}^{3}$ denote the force sensor reference and $\hat{\mathbf{F}}_{\mathrm{ext}}(k)\in\mathbb{R}^{3}$ denote the estimated force. The force-magnitude RMSE is
\begin{equation}
    \mathrm{RMSE}_{\|\mathbf{F}\|}
    =
    \sqrt{
        \frac{1}{|\mathcal{T}|}
        \sum_{k\in\mathcal{T}}
        \left(
            \|\hat{\mathbf{F}}_{\mathrm{ext}}(k)\|_2
            -
            \|\mathbf{F}_{\mathrm{ref}}(k)\|_2
        \right)^2
    },
    \label{eq:mag_rmse}
\end{equation}
Because the trials differ in contact force level, we also report the magnitude error normalized by the largest reference force of the trial,
\begin{equation}
    e(k)
    =
    \frac{
        \|\hat{\mathbf{F}}_{\mathrm{ext}}(k)\|_2
        -
        \|\mathbf{F}_{\mathrm{ref}}(k)\|_2
    }{
        \max_{k'\in\mathcal{T}}\|\mathbf{F}_{\mathrm{ref}}(k')\|_2
    },
    \label{eq:normalized_error}
\end{equation}
reported as a percentage. 

We also report error against motion speed by indexing samples by the normalized joint speed
\begin{equation}
    \zeta(k)
    =
    \max_{i\in\{1,2,3\}}
    \frac{|\dot q_i(k)|}{\dot q_{\mathrm{ref},i}},
    \label{eq:normalized_speed}
\end{equation}
where $\dot q_{\mathrm{ref},i}$ are the reference speeds of Eq.~\eqref{eq:velocity_scale}. 

In addition to force magnitude, we also benchmark the force-vector RMSE:
\begin{equation}
    \mathrm{RMSE}_{\mathbf{F}}
    =
    \sqrt{
        \frac{1}{|\mathcal{T}|}
        \sum_{k\in\mathcal{T}}
        \|
            \hat{\mathbf{F}}_{\mathrm{ext}}(k)
            -
            \mathbf{F}_{\mathrm{ref}}(k)
        \|_2^2
    }.
    \label{eq:vec_rmse}
\end{equation}

Moreover, to quantify non-contact false positives, we define the set $\mathcal{L}$ of data where the reference force magnitude is less than or equal to $F_{\mathrm{low}}$:
$
    \mathcal{L}
    =
    \left\{
        k\in\mathcal{T}:
        \|\mathbf{F}_{\mathrm{ref}}(k)\|_2
        \leq F_{\mathrm{low}}
    \right\},
$
and the false-positive rate FP as the fraction of data in $\mathcal{L}$ where the estimated external force magnitude
$\|\hat{\mathbf{F}}_{\mathrm{ext}}\|_2$ is greater than or equal to a contact threshold, $F_{\mathrm{FP}}$:
\begin{equation}
    \mathrm{FP}
    =
    \frac{\left|\left\{
        k\in\mathcal{L}:
        \|\hat{\mathbf{F}}_{\mathrm{ext}}(k)\|_2\geq F_{\mathrm{FP}}
    \right\}\right|}
    {|\mathcal{L}|}.
    \label{eq:fp_rate}
\end{equation}
For the hybrid analysis, $F_{\mathrm{low}}=1$~N and $F_{\mathrm{FP}}=2$~N. 
Contact force-magnitude RMSE is computed by restricting Eqs.~\eqref{eq:mag_rmse} and \eqref{eq:vec_rmse} to samples satisfying
$\|\mathbf{F}_{\mathrm{ref}}(k)\|_2\geq2$~N.

Finally, we report the time constant of each causal filter as a measure of its response speed, measured from its step response as the time to reach $63\%$ of the final value~\cite{Oppenheim2010}. For the EMA this equals $1/K_j$; for the Kalman filter it is $-\Delta t/\ln(1-\bar K)$, where $\Delta t$ is the sampling interval and $\bar K$ is calculated from Eq.~\eqref{eq:kf_gain}. The smoothed deadband is a memoryless gain and contributes no additional lag.

For the palpation analysis, let $\mathbf{x}(k)$ denote the measured Cartesian tool position and $d(k)=\|\mathbf{x}(k)-\mathbf{x}(0)\|_2$ its displacement from the initial recorded position. The pointwise relative stiffness of the reference and of the estimate are
\begin{equation}
    K_{\mathrm{ref}}(k)=\frac{\|\mathbf{F}_{\mathrm{ref}}(k)\|_2}{d(k)},
    \qquad
    \hat K_{\mathrm{est}}(k)=\frac{\|\hat{\mathbf{F}}_{\mathrm{ext}}(k)\|_2}{d(k)}.
    \label{eq:pointwise_stiffness}
\end{equation}
For each phantom and method, we report the mean and standard deviation of the relative stiffness values. 
We also calculate RMSE and Spearman correlation across the seven phantoms with the force sensor reference.

\section{Results}
	
\subsection{Friction Identification}
\label{sec:friction_results}

Table~\ref{tab:friction_id_summary}
compares the global friction identification errors. Across the dedicated sweep datasets, memoryless Coulomb--viscous models reduce the gross velocity-dependent component but fail to reproduce the hysteresis and memory around velocity reversals. Dahl, elastic, and GMS models reproduce the observed hysteresis and pre-sliding behavior more consistently and get lower RMSE than the memoryless baselines for J1--J3. GMS obtained the lowest error for each joint. The largest reduction relative to the Coulomb--viscous model occurred for J3, whose RMSE decreased from 1.323 to 0.670~N.
	
\begin{table}[htbp]
    \centering
    \caption{Pooled friction-identification RMSE for the five
    friction models considered in this study. The lowest RMSE
    for each joint is shown in bold.}
    \label{tab:friction_id_summary}
    \scriptsize
    \resizebox{\columnwidth}{!}{%
        \begin{tabular}{lccc}
            \toprule
            Model
            & J1 (\(\mathrm{Nm}\))
            & J2 (\(\mathrm{Nm}\))
            & J3 (\(\mathrm{N}\)) \\
            \midrule
            Regularized Coulomb
                & 0.34 & 0.57 & 1.32 \\
            Piecewise Coulomb
                & 0.45 & 0.65 & 1.37 \\
            Dahl
                & 0.21 & 0.47 & 0.70 \\
            Single-state elastic
                & 0.21 & 0.48 & 0.73 \\
            Constrained GMS
                & \textbf{0.20}
                & \textbf{0.47}
                & \textbf{0.67} \\
            \bottomrule
        \end{tabular}%
    }
\end{table}
	
\begin{figure}[htbp]
    \centering
    \includegraphics[width=0.75\columnwidth]{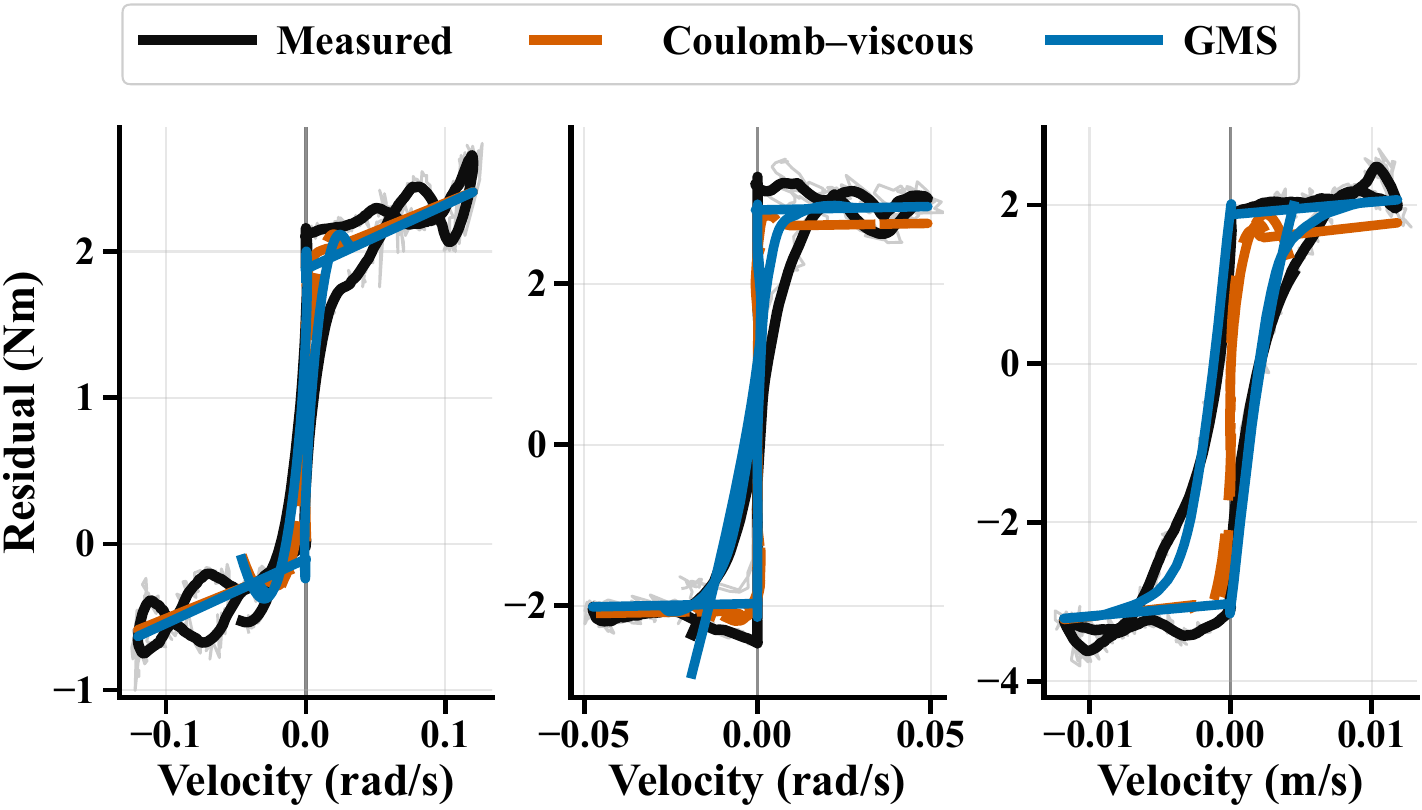}
    \caption{Representative friction fits for J1, J2, and J3, from left to right. Residual units are Nm for J1--J2 and N for J3. The light gray traces show the raw gravity-compensated residuals and the black traces show the same measurements after smoothing for visualization.}
    \label{fig:j2_single_trace}
\end{figure}

Fig.~\ref{fig:j2_single_trace} shows representative fits over one sweep for each joint. The memoryless Coulomb--viscous model captures the overall directional change but not the reversal trajectories. The Dahl and GMS predictions follow the measured reversal behavior more closely. Together with the aggregate errors in Table~\ref{tab:friction_id_summary}, this result supports selecting GMS for the force estimation and palpation experiments below.	
	
\subsection{Friction-Separated Free-Space Retraining}
\label{subsec:fric_sep_results}
\begin{figure}[htbp]
    \centering
    \includegraphics[width=1\columnwidth]{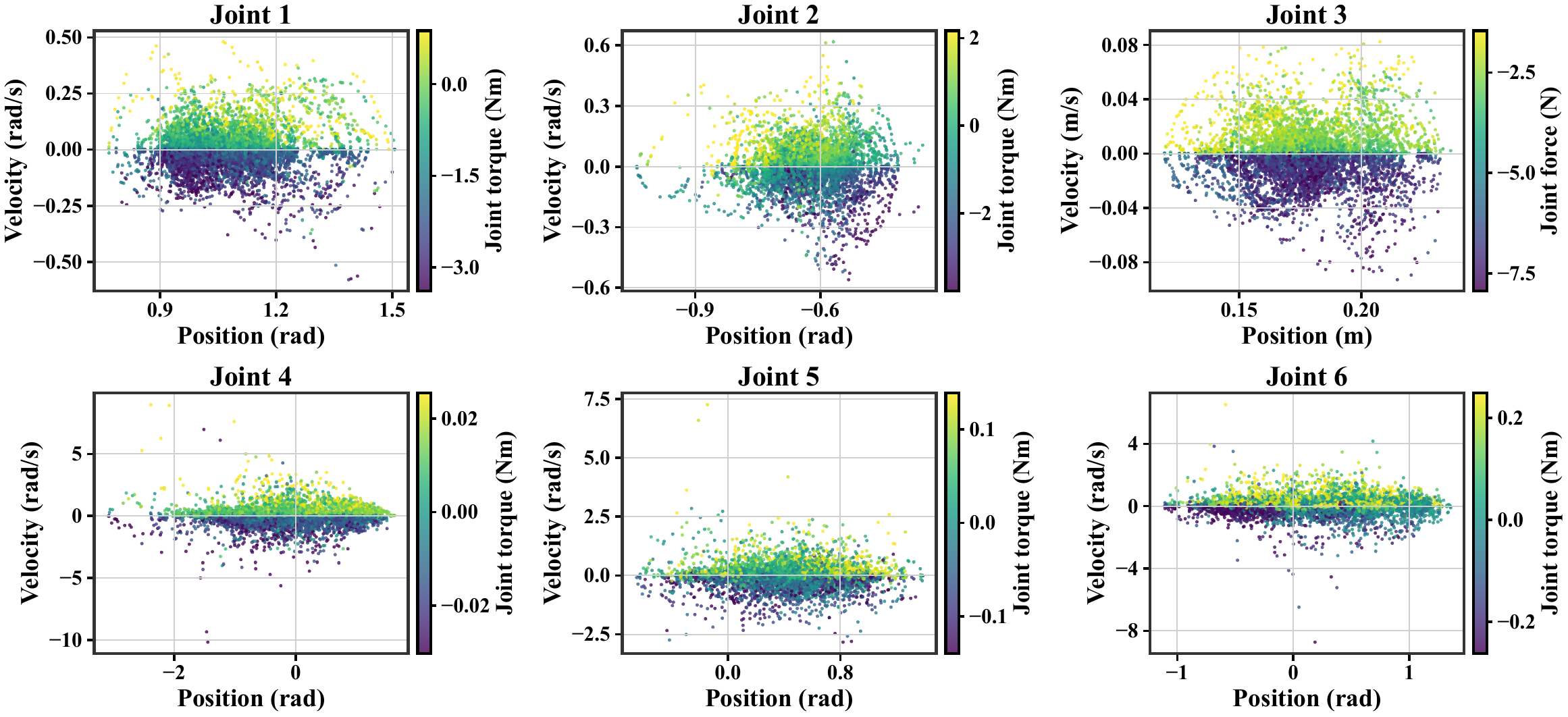}
    \caption{Free-space training-state coverage. Each panel shows
    joint position and velocity, colored by measured joint torque or
    force.}
    \label{fig:lstm_arch_training_map}
\end{figure}

Figure~\ref{fig:lstm_arch_training_map} shows the joint position--velocity coverage of the free-space training data. 

The training samples span both velocity directions and the joint-position ranges used in the validation trajectories. Table~\ref{tab:fric_sep_ablation} reports an exploratory J3 retraining study varying the subtraction gain $\beta$ of Eq.~\eqref{eq:nonfriction_training_torque}, the training window length $w$, and the torque scale $\tau_{\mathrm{s},3}$ defined in Sec.~\ref{subsec:free_space_torque_models}. All entries report J3 validation torque RMSE. The previously trained nominal estimator of \cite{Yang2025TMRB} gives 3.576\,N on the same validation set, whereas the retrained nominal model ($\beta=0$) gives 0.606\,N. Retraining therefore accounts for most of the reduction. Subtracting part of the identified friction lowers the error further to 0.565\,N at $\beta=0.30$, and shortening the window to $w=250$ gives the lowest error among these runs at 0.524\,N. The torque scale matters more than either setting, with $\tau_{\mathrm{s},3}=5$ degrading the fit to 2.431\,N.
	
\begin{table}[htbp]
    \centering
    \caption{Exploratory friction-separated free-space retraining ablation for the insertion joint J3. Values are J3 validation torque RMSE in N. Unless listed otherwise, each run uses $w=500$, $\tau_{\mathrm{s},3}=30$, and a 128-unit two-layer network. The previously trained nominal estimator of~\cite{Yang2025TMRB} gives 3.576\,N on the same validation set.}
    \label{tab:fric_sep_ablation}
    \footnotesize
    \begin{tabular}{llc}
        \toprule
        Subtraction gain & Setting & J3 val. RMSE (N) \\
        \midrule
        $\beta=0$ & $w=500$ & 0.61 \\
        $\beta=0.10$ & $w=500$ & 0.60 \\
        $\beta=0.20$ & $w=500$ & 0.57 \\
        $\beta=0.30$ & $w=500$ & 0.57 \\
        $\beta=0.20$ & $w=250$ & \textbf{0.52} \\
        $\beta=0.20$ & $w=1000$ & 0.74 \\
        $\beta=0.20$ & $\tau_{\mathrm{s},3}=5$ & 2.43 \\
        $\beta=0.20$ & $\tau_{\mathrm{s},3}=100$ & 0.67 \\
        \bottomrule
    \end{tabular}
\end{table}

\subsection{Residual Filtering Ablation}
	
Table~\ref{tab:filter_ablation} reports a residual-filtering ablation on the teleoperated contact dataset using the nominal free-space estimator before friction compensation.
\revised{The rows in Table~\ref{tab:filter_ablation} are: \emph{Direct}, the unfiltered residual $r_\tau$; \emph{EMA}, the first-order filter of Eq.~\eqref{eq:residual_ema} applied directly to $r_\tau$; \emph{Kalman}, the filter described above; \emph{SD-EMA}, the smoothed-deadband EMA filter of Eq.~\eqref{eq:sd_ema} applied to $r_\tau$; and \emph{SD-Kalman}, the same smoothed deadband followed instead by the Kalman update.
}
EMA and Kalman filtering reduce force-magnitude RMSE and the false-positive rate, but neither can explicitly reject a persistent free-space offset. Adding the smoothed deadband provides further false-positive suppression. Among the training-fixed variants, SD-Kalman achieves slightly better results than SD-EMA on all three metrics. However, SD-EMA has a smaller time constant and a simpler
implementation. We therefore retain SD-EMA for the combined pipeline; its shorter time constant also suggests less smoothing lag, although latency is not benchmarked directly.

Estimating $\sigma_{r,j}$ from the complete test recording would make the overall processing pipeline noncausal even though the filter recursion itself is causal. We therefore calculate $\sigma_{r,j}$ from the corresponding free-space training residuals and hold it fixed during testing. Relative to the recording-wide calculation, the training-fixed SD-EMA changes full-sequence magnitude RMSE from 1.980 to 2.101\,N and contact magnitude RMSE from 2.169 to 2.340\,N, while its false-positive rate changes from 0.429 to 0.423. SD-Kalman shows a similarly modest change. Thus, enforcing test-time causality does not substantially alter filtering performance.

\begin{table}[htbp]
		\centering
		\caption{Residual-filtering ablation on teleoperated contact data. RMSE values are in N and FP is the force false-positive rate.}
		\label{tab:filter_ablation}
		\scriptsize
		\resizebox{\columnwidth}{!}{%
			\begin{tabular}{lcccc}
				\toprule
				Method & Time const. (ms) & $\mathrm{RMSE}_{\|\mathbf{F}\|}$ & $\mathrm{RMSE}_{\mathbf{F}}$ & FP \\
\midrule
Direct                         & --  & 2.34 & 2.36 & 0.65 \\
EMA                            & ~67  & 2.15 & 2.22 & 0.53 \\
Kalman                         & 125 & 2.13 & 2.23 & 0.49 \\
SD-EMA (recording-wide)        & ~67  & 1.98 & 2.17 & 0.43 \\
SD-EMA (training-fixed)        & ~67  & 2.10 & 2.34 & 0.42 \\
SD-Kalman (recording-wide)     & 125 & 1.96 & 2.16 & 0.40 \\
SD-Kalman (training-fixed)     & 125 & 2.08 & 2.32 & 0.38 \\
				\bottomrule
			\end{tabular}
		}
	\end{table}

\subsection{Low-Speed Contact}

\begin{figure}[htbp]
		\centering
		\includegraphics[width=0.8\columnwidth]{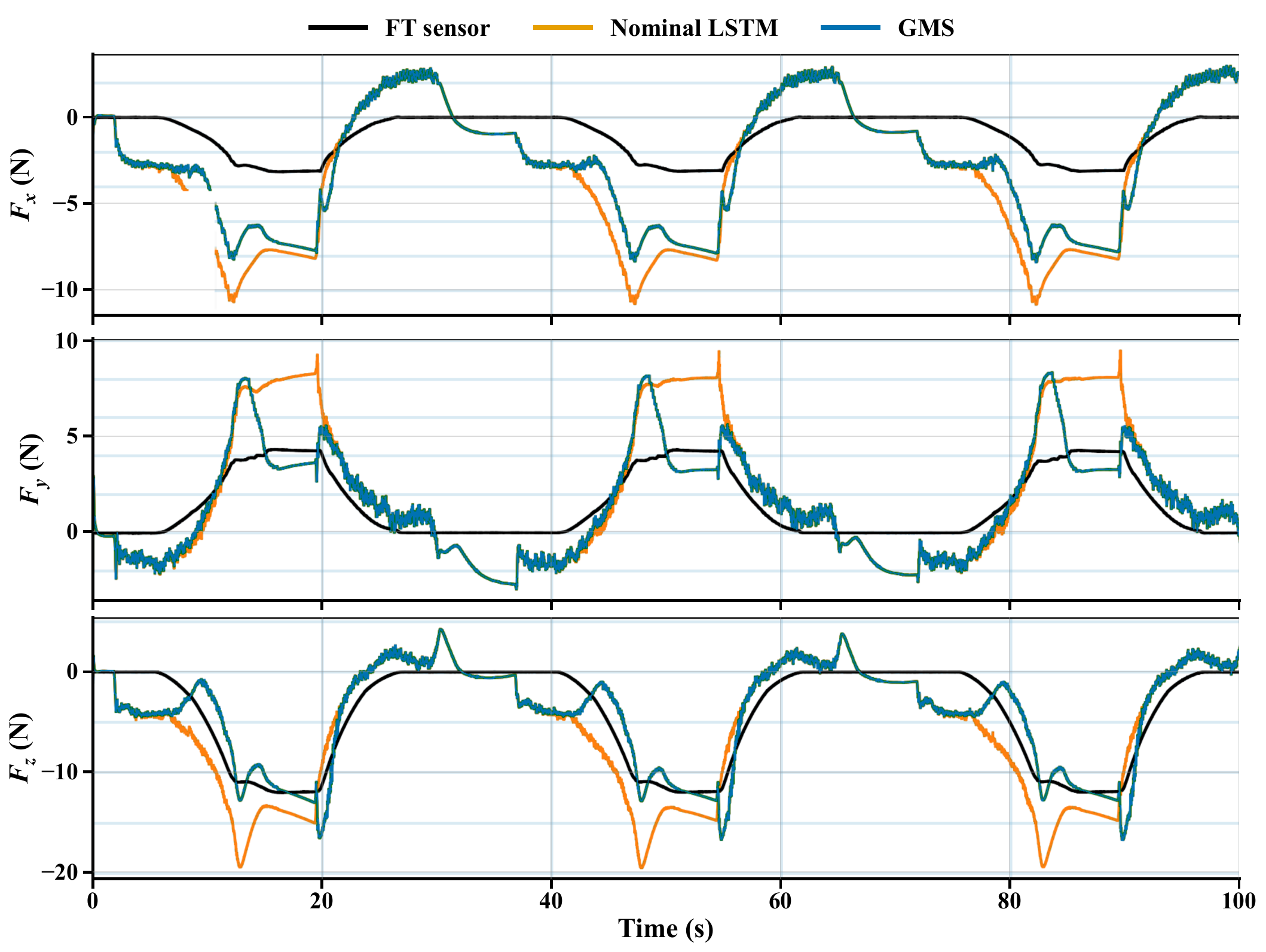}
		\caption{Per-axis force estimates for controlled slow-contact Trial B. The largest correction appears in the axes where the nominal estimator produces systematic overestimation during contact.}
		\label{fig:slow_components}
	\end{figure}

Table~\ref{tab:slow_results} summarizes the low-speed contact results for the nominal LSTM, GMS friction compensation alone, the smoothed-deadband EMA filter alone, and their combination. Friction compensation reduces contact magnitude RMSE more than filtering alone across all slow-contact datasets, and the combined method is best or tied-best in every trial.
This supports the hypothesis that slow contact contains a friction or pre-sliding residual that is not fully captured by the learned free-space model. Fig.~\ref{fig:slow_components} shows that the correction concentrates in the axes where the nominal estimator systematically overestimates rather than shrinking the magnitude uniformly.
	
\begin{table}[htbp]
	\centering
	\caption{Low-speed contact magnitude RMSE, in Newtons, for nominal LSTM \cite{Yang2025TMRB}, friction compensation only (GMS), residual filtering only (SD-EMA), and both GMS and SD-EMA (Combined).}
	\label{tab:slow_results}
	\scriptsize
	\resizebox{\columnwidth}{!}{%
		\begin{tabular}{lrrrr}
			\toprule
			Trial & LSTM & GMS & SD-EMA & Combined \\
			\midrule
			Teleop slow contact & 3.16 & \textbf{1.69} & 2.62 & \textbf{1.69} \\
			Auto slow contact & 5.60 & 2.81 & 5.36 & \textbf{2.57} \\
			Controlled slow A & 5.18 & 2.25 & 4.85 & \textbf{2.00} \\
			Controlled slow B & 5.33 & 2.06 & 5.06 & \textbf{1.91} \\
			Controlled slow C & 5.81 & 1.30 & 5.88 & \textbf{0.93} \\
			Controlled slow D & 11.12 & 3.35 & 11.08 & \textbf{3.28} \\
			\bottomrule
		\end{tabular}
	}
\end{table}
	
	
	
\subsection{Fast/Slow Hybrid Teleoperation}
Table~\ref{tab:hybrid_results} compares the nominal LSTM baseline, GMS friction compensation alone, smoothed-deadband EMA filtering alone, and the selected combined pipeline on the hybrid teleoperation trial.
The selected pipeline uses GMS friction compensation with velocity-dependent scaling followed by smoothed-deadband EMA filtering.
	
\begin{table}[htbp]
		\centering
		\caption{Fast/slow hybrid teleoperation results. RMSE values are in newtons; the percentage column is the normalized error of Eq.~\eqref{eq:normalized_error} and FP is the false-positive rate of Eq.~\eqref{eq:fp_rate}.}
		\label{tab:hybrid_results}
		\scriptsize
		\resizebox{\columnwidth}{!}{%
			\begin{tabular}{lccccc}
				\toprule
				Method & $|\!F\!|$ RMSE & $|\!F\!|$ RMSE (\%) & Vector RMSE & Contact $|\!F\!|$ RMSE & FP \\
				\midrule
				Nominal LSTM & 2.36 & 16.7 & 4.60 & 2.01 & 0.67 \\
				GMS & 2.30 & 16.3 & 3.79 & 1.75 & 0.59 \\
				SD-EMA & 1.45 & 10.3 & 3.35 & 1.44 & 0.23 \\
				Combined & \textbf{1.22} & \textbf{~8.7} & \textbf{2.28} & \textbf{1.20} & \textbf{0.11} \\
				\bottomrule
			\end{tabular}
		}
	\end{table}

The combined pipeline reduces full-sequence force-magnitude RMSE from 2.36\,N to 1.22\,N, or from 16.7\,\% to 8.7\,\% of the maximum reference force, and reduces the false-positive rate from 0.67 to 0.11.
Friction compensation alone (GMS) improves contact RMSE but leaves many low-force false positives, while filtering alone (SD-EMA) suppresses false positives but does not correct the low-speed friction component as effectively.

\begin{figure}[htbp]
		\centering
		\includegraphics[width=0.85\columnwidth]{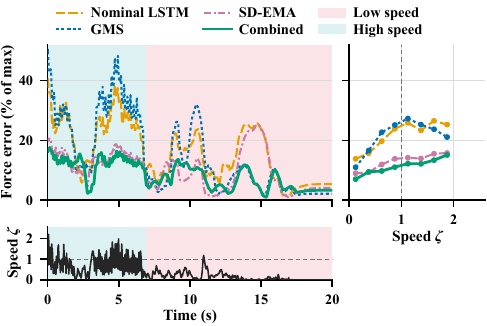}
		\caption{Force-magnitude error of the four methods in
Table~\ref{tab:hybrid_results}, over a 20\,s stretch of the hybrid trial that begins with fast free-space motion and ends in slow contact. Error is $e(k)$ from Eq.~\eqref{eq:normalized_error}, a percentage of the largest force recorded in the trial (14.1\,N). Top left: error over time. Bottom left: normalized joint speed $\zeta$ from
Eq.~\eqref{eq:normalized_speed}, where $\zeta=1$ is the reference speed. Right: the same error against $\zeta$, over the whole trial. Shading separates the fast and slow stretches: a stretch is called fast when $\zeta$ averages above 0.5 over a 2\,s window.}
		\label{fig:hybrid_error}
\end{figure}

Figure~\ref{fig:hybrid_error} shows the estimated force errors of the same four methods over time and against joint speed, using the normalized error of Eq.~\eqref{eq:normalized_error}.
During the fast free-space portion, the nominal LSTM and the friction-only estimator behave almost identically and are at their worst, while the selected pipeline stays well below both.
The ranking changes in the slow-contact portion that follows, where filtering alone becomes worse than the selected pipeline.
The side panel explains why the friction term needs the speed scaling of Eq.~\eqref{eq:velocity_scale}.
Friction compensation helps only when the arm moves at low speed; as speed increases, the error rises above the nominal LSTM and stays there up to the reference speed.
The friction models are fitted to quasi-static sweeps, so using them unchanged at speed adds more error than it removes.
The selected pipeline scales the friction term down as speed rises, and is the lowest curve at every speed.
	
	
\subsection{Stiffness Palpation}
	
\begin{figure}[htbp]
		\centering
		\includegraphics[width=0.8\columnwidth]{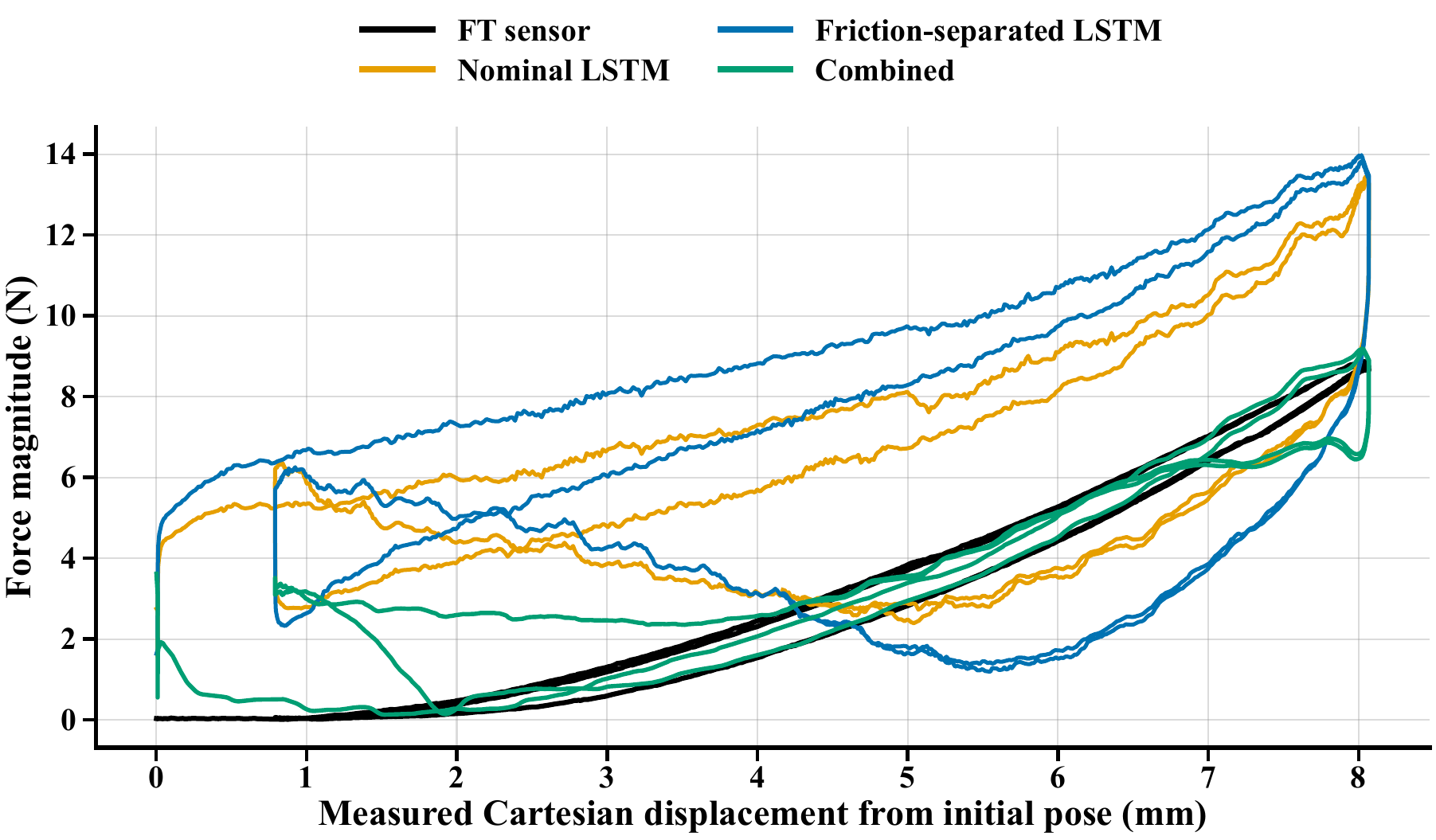}
		\caption{Representative silicone-phantom force--displacement curve. Displacement is measured from the robot Cartesian position relative to the contact point. The combined pipeline is substantially closer to the force/torque sensor reference than the nominal and friction-separated LSTM estimates.}
		\label{fig:stiffness_loop}
	\end{figure}

\begin{figure}[htbp]
		\centering
		\includegraphics[width=0.8\columnwidth]{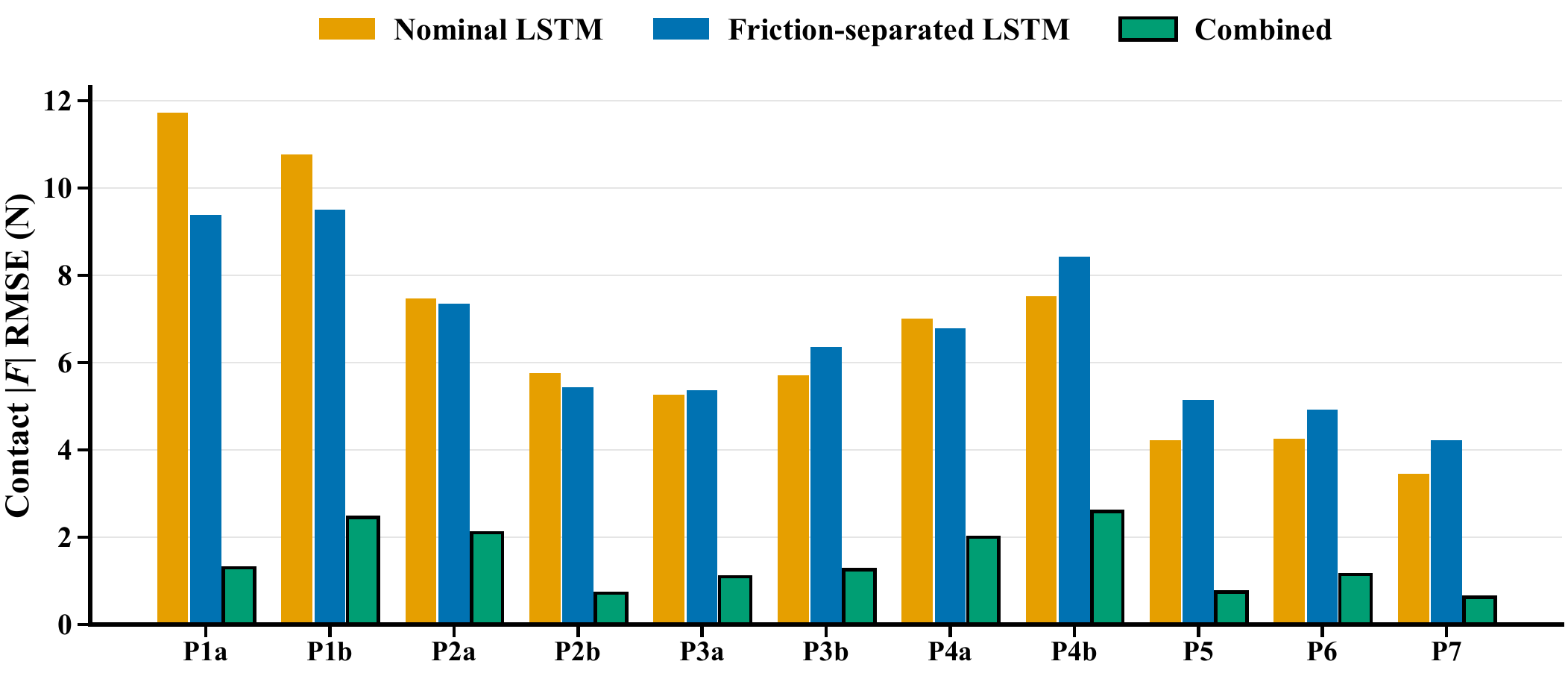}
		\caption{Contact force-magnitude RMSE across the silicone-phantom palpation trials. The combined pipeline reduces contact force errors for every trial. Labels “a” and “b” denote palpations performed at different positions on the same phantom.}
		\label{fig:stiffness_rmse_bar}
	\end{figure}

Figure~\ref{fig:stiffness_loop} shows a representative force--displacement curve using measured Cartesian displacement from the contact point.
The nominal and friction-separated LSTM estimates overestimate contact force, while the combined pipeline follows the force/torque sensor curve more closely.
This behavior is consistent across all phantom trials: mean contact force-magnitude RMSE decreases from 6.65\,N for the nominal estimator to 1.46\,N for the combined pipeline, and mean contact vector RMSE decreases from 7.95\,N to 2.66\,N. Figure~\ref{fig:stiffness_rmse_bar} shows the per-trial breakdown behind these means.
	
Table~\ref{tab:stiffness_phantoms} reports the relative stiffness of Eq.~\eqref{eq:pointwise_stiffness} for each phantom.
The nominal estimator overestimates every phantom, by 680\,N/m on average, and its spread within a trial is several times wider than that of the sensor reference.
Friction-separated training alone does not remove this offset.
With the combined pipeline the mean bias falls to 112\,N/m, the correlation with the sensor reference rises from 0.858 to 0.983, and the RMSE of the per-phantom means falls from 716.0\,N/m to 144.8\,N/m. The ranking of the phantoms is already broadly preserved without compensation and improves with it, from a Spearman coefficient of 0.750 to 0.857, so compensation mainly recovers the absolute stiffness rather than the ordering.
	
\begin{table}[htbp]
		\centering
		\caption{Pointwise relative stiffness in N/m over the loaded portion of each palpation trial, reported as mean $\pm$ standard deviation. Phantom entries average repeated palpations when applicable (e.g., P1 averages P1a and P1b). The last three rows compare each estimator with the force/torque-sensor reference.}
		\label{tab:stiffness_phantoms}
		\scriptsize
		\resizebox{\columnwidth}{!}{%
			\begin{tabular}{lrrrr}
				\toprule
								Phantom & FT sensor & Nominal LSTM & Friction-separated LSTM & Combined \\
				\midrule
				P1 & $250\pm13$ & $1364\pm485$ & $1180\pm492$ & $462\pm82$ \\
				P2 & $783\pm69$ & $1573\pm426$ & $1446\pm527$ & $909\pm170$ \\
				P3 & $338\pm19$ & $894\pm302$ & $906\pm361$ & $437\pm96$ \\
				P4 & $307\pm33$ & $1108\pm265$ & $1096\pm372$ & $569\pm81$ \\
				P5 & $870\pm44$ & $1365\pm303$ & $1417\pm396$ & $883\pm117$ \\
				P6 & $1529\pm72$ & $2138\pm388$ & $2178\pm460$ & $1614\pm185$ \\
				P7 & $1053\pm63$ & $1448\pm302$ & $1464\pm405$ & $1039\pm103$ \\
				\midrule
				Spearman $\rho$ & --- & 0.750 & 0.821 & \textbf{0.857} \\
				RMSE & --- & 716.00 & 669.50 & \textbf{144.80} \\
                Bias (N/m) & --- & $+680.00$ & $+650.90$ & $\mathbf{+111.80}$ \\
				\bottomrule
			\end{tabular}
		}
\end{table}

	\section{Discussion}
	
	\subsection{Friction Compensation Helps in Some Regimes}
	
Tables~\ref{tab:slow_results} and \ref{tab:hybrid_results} support a regime-dependent interpretation, and in both the combined pipeline is the best or tied-best estimator.
In slow contact, the end effector moves through small velocities and repeated micro-reversals.
This is precisely the operating region where Coulomb uncertainty, pre-sliding displacement, and hysteresis produce large errors in a torque residual.
In that regime, a hysteretic friction correction reduces the apparent external force error.

In fast teleoperation, the dominant term is instead the controller-transient part of $\boldsymbol{\epsilon}_u$ in Eq.~\eqref{eq:decomposition}.
The teleoperation controller tracks master-side commands, and the resulting joint motion can create large residuals even in free space, which a friction model identified from quasi-static sweeps does not represent.
For that regime, causal smoothed-deadband EMA filtering is more effective because it targets non-contact bias and false positives directly.

It is worth noting that neither component is specific to the dVRK-Si. Friction identification requires only quasi-static joint sweeps and an estimate of the free-space dynamics, and the residual filter requires only the joint velocity and the torque residual. The same pipeline therefore applies to the dVRK, and more broadly to cable- and belt-driven manipulators whose sensorless force estimates are limited by joint friction rather than by sensing resolution.

	
	
	\subsection{Limitations}
	\revised{\label{sec:limitations}}
	
	Several limitations remain.
	First, \revised{the friction parameters were selected from the available quasi-static sweep datasets only}; additional held-out friction identification across collection days would better quantify long-term parameter drift.
	Second, the fixed GMS element weights and relative slip distances are heuristic hyperparameters; future work should evaluate sensitivity to the number of elements and basis shape.
    Third, the rotation relating the PSM base frame to the force-sensor frame was taken from the mounting geometry rather than calibrated. Because this registration is a pure rotation, it leaves $\|\mathbf F\|_2$ unchanged and therefore does not affect the force-magnitude, false-positive, or stiffness results; it does bound the accuracy of the vector RMSE comparisons, which are the only results that depend on the direction of the estimated force.
	Fourth, although the hybrid experiment tests transfer across two PSM arms and mounting configurations, the results should still be interpreted as evidence of transfer potential rather than a claim of universal parameters.
    Finally, the palpation analysis reports a relative stiffness rather than a material property. The displacement $d(k)$ in Eq.~\eqref{eq:pointwise_stiffness} is obtained from the robot forward kinematics and appears in both the reference and the estimated stiffness, so the force-sensor values verify the estimated force but do not provide an independent reference for stiffness itself. Assessing absolute accuracy would require specimens of independently known stiffness together with an external measurement of tool displacement.
	
	\section{Conclusion}
	
	This paper proposes improvements to sensorless force estimation on the dVRK-Si through compensating for friction and transient effect.
	Friction identification shows that hysteretic models best represent the proximal-joint behavior observed in slow sweeps.
	When applied to slow contact datasets, friction compensation substantially reduces contact force magnitude error.
	For fast teleoperation, however, causal residual filtering is more effective than friction compensation alone, indicating that transient false positives are a separate error source. The final combined pipeline uses GMS friction compensation with velocity-dependent scaling and smoothed-deadband EMA filtering to address both effects. These findings support adapting sensorless force estimation to the motion regime as a practical foundation for more reliable robotic interaction. Beyond force reconstruction, this approach could support more faithful haptic feedback and digital twins that better capture tool–environment interaction, motivating future evaluation of its benefits in downstream tasks.
	
\section*{Acknowledgment}
	
	\revised{The authors thank Anton Deguet and Brendan Burkhart (Johns Hopkins University), James Ferguson, Alan Kuntz and Mingyeung Wu (Vanderbilt), Dale Bergman, Haoying Zhou and Alessandro Gozzi (Intuitive Surgical) for their technical assistance and helpful discussions.}

\appendices
\section{Global Hysteretic Friction Parameters}
\revised{\label{app:hysteresis_params}}
	
	\begin{table}[htbp]
		\centering
		\caption{Identified parameters for the three hysteretic friction models. $F_c$ and $F_o$ are in Nm for J1--J2 and N for J3; $F_v$ is in Nm$\cdot$s/rad and N$\cdot$s/m, respectively.}
		\label{tab:hysteresis_params}
		\scriptsize
		\resizebox{\columnwidth}{!}{%
			\begin{tabular}{llrrrc}
				\toprule
				Model & Joint & $F_c$ & $F_v$ & $F_o$ & Internal parameter \\
				\midrule
				Dahl & J1 & 0.986 & 4.465 & 0.889 & $\sigma_0=4.99{\times}10^4$ \\
				Dahl & J2 & 0.956 & 2.237 & 0.022 & $\sigma_0=2.23{\times}10^3$ \\
				Dahl & J3 & 2.400 & 12.821 & -0.704 & $\sigma_0=7.81{\times}10^3$ \\
				Elastic & J1 & 0.977 & 4.569 & 0.888 & $\delta=4.30{\times}10^{-5}$ \\
				Elastic & J2 & 0.941 & 2.335 & 0.023 & $\delta=2.88{\times}10^{-4}$ \\
				Elastic & J3 & 2.354 & 14.673 & -0.702 & $\delta=4.89{\times}10^{-4}$ \\
				GMS & J1 & 0.991 & 4.403 & 0.888 & $\delta_{\mathrm{GMS}}=2.90{\times}10^{-5}$ \\
				GMS & J2 & 0.966 & 2.174 & 0.018 & $\delta_{\mathrm{GMS}}=4.29{\times}10^{-4}$ \\
				GMS & J3 & 2.448 & 11.123 & -0.701 & $\delta_{\mathrm{GMS}}=3.91{\times}10^{-4}$ \\
				\bottomrule
			\end{tabular}
		}
	\end{table}
	
	\section{Fixed Final-Estimator Settings}
	\label{app:fixed_params}
	
	\begin{table}[htbp]
		\centering
		\caption{Fixed LSTM and friction-compensation settings used in the final experiments.}
		\label{tab:final_model_settings}
		\scriptsize
		\resizebox{\columnwidth}{!}{%
			\begin{tabular}{ll}
				\toprule
				Setting & Value \\
				\midrule
				LSTM input & Joint position and velocity window $(q,\dot q)$ \\
				Training window length & 500 samples \\
				LSTM hidden dimension / layers & 64 / 1 \\
				Batch size / learning rate & 128 / $10^{-3}$ \\
				Nominal LSTM epochs & 4000 \\
				Friction-separated LSTM epochs & 4000 \\
				Torque scale $\tau_{\mathrm{s}}$ & $[10,10,30]$ \\
				Friction-separated training joints & J1--J3 \\
				Training-time friction model & GMS model, J1--J3 \\
				Test-time friction term & GMS model, J1--J3 \\
				Friction subtraction gain & $\beta=1$ \\
				\bottomrule
			\end{tabular}
		}
	\end{table}

	\begin{table}[htbp]
		\centering
		\caption{\revised{Fixed velocity-scaling, residual-filter, and evaluation settings used for the residual-filtering ablation and the final hybrid pipeline.}}
		\label{tab:final_filter_settings}
		\scriptsize
		\resizebox{\columnwidth}{!}{%
			\begin{tabular}{ll}
				\toprule
				Setting & Value \\
				\midrule
				Reference speeds $(\dot q_{\mathrm{ref},1},\dot q_{\mathrm{ref},2},\dot q_{\mathrm{ref},3})$ & $(0.1124,0.1134,0.0236)$ \\
				\revised{Velocity-scaling} width fraction $c_\gamma$ & 0.50 \\
				\revised{Velocity-scaling} temporal smoothing & None \\
				EMA gain $K_j$ & 15.0 \\
				Deadband multiplier $c_{\mathrm{db}}$ & 20.0 \\
				Joint deadband multipliers $c_j$ & $(1,1,0.25)$ \\
                Residual-noise scale $\boldsymbol{\sigma}_r$
& $(0.0539,\;0.0617,\;0.0679)$ \\
				Deadband transition width $c_w$ & 0.80 \\
				Motion-score percentile & 90th percentile of $|\dot q_j|$ \\
				Motion-score width fraction $c_s$ & 0.35 \\
				Motion deadband scale $c_m$ & 1.0 \\
                Kalman noise ratio $c_{\mathrm{kf}}$ & 0.08 \\
				Contact threshold $F_{\mathrm{FP}}$ & 2 N \\
				Low-force threshold $F_{\mathrm{low}}$ & 1 N \\
				\bottomrule
			\end{tabular}
		}
	\end{table}

\bibliographystyle{IEEEtran}
	\bibliography{refs}

\end{document}